\documentclass{article}

\usepackage{iclr2027_conference,times}

\usepackage{amsmath,amsfonts,bm}

\def\eqref#1{equation~\ref{#1}}

\def\1{\bm{1}}

\DeclareMathAlphabet{\mathsfit}{\encodingdefault}{\sfdefault}{m}{sl}
\SetMathAlphabet{\mathsfit}{bold}{\encodingdefault}{\sfdefault}{bx}{n}

\usepackage{hyperref}
\usepackage{url}
\usepackage{booktabs}
\usepackage{amsmath}
\usepackage{amssymb}
\usepackage{graphicx}
\graphicspath{{figures/}}
\usepackage{wrapfig}
\usepackage{amsmath}
\usepackage{amssymb}
\usepackage{amsthm}
\usepackage{mathtools}
\usepackage{enumitem}
\usepackage{booktabs}
\usepackage{multirow}
\usepackage{graphicx}

\usepackage{hyperref}
\usepackage{url}
\usepackage{xcolor}
\definecolor{top1red}{RGB}{200,0,0}
\definecolor{top2blue}{RGB}{0,80,200}
\newcommand{\best}[1]{\textcolor{top1red}{\textbf{#1}}}
\newcommand{\second}[1]{\textcolor{top2blue}{\underline{#1}}}

\newtheorem{proposition}{Proposition}
\newtheorem{lemma}{Lemma}
\newtheorem{remark}{Remark}

\title{Spatial-as-Refinement: Gated Graph Operators over Strong Temporal Predictors for Scalable Spatio-Temporal Forecasting}

\newcommand{\authorrow}[1]{\makebox[\dimexpr\textwidth-2\tabcolsep\relax][s]{#1}}
\author{\authorrow{%
  Vinh Pham\thanks{Lead author: \texttt{vpham47@gatech.edu}.}\hspace{0.5em}\hfill
  Jevon Twitty\hfill
  Shihao Yang\thanks{Corresponding authors: \texttt{shihao.yang@isye.gatech.edu}, \texttt{jlu414@gatech.edu}.}\hspace{0.5em}\hfill
  Jiecheng Lu\footnotemark[2]\hspace{0.5em}}\\[3pt]
\authorrow{\hfill Georgia Institute of Technology\hfill}}

\iclrfinalcopy  %

\begin{document}

\maketitle

\begin{abstract}
Graph-based spatio-temporal forecasters route information through a learned adjacency at every encoder layer, with graph operators as the substrate and temporal operators interleaved at every depth. We argue this convention is structurally fragile when the learned adjacency is noisy, as it often is on fragmented sensor networks. Under a perturbed-adjacency model, we show that substrate placement yields a noise bound that compounds multiplicatively through the operator norms of all other layers, so the optimizer cannot silence one bad layer without discarding the signal it carries. We propose \textbf{GraFT}, built on a structural reordering we call \emph{spatial-as-refinement}: a per-sensor temporal predictor first produces a complete forecast, and a small stack of $\alpha$-gated graph blocks refines it through residual updates $y \leftarrow y + \alpha \cdot \mathrm{LN}(\mathcal{G}(y))$, each gate initialized to zero. Under the same model, this reordering replaces the multiplicative bound with one that is exactly zero when gates are closed and confines noise to a channel each layer's gate controls independently. The same operator is therefore a liability or an asset depending only on where it sits, and the optimizer decides how much to use it from data alone. Experiments on controlled synthetic and real-world data confirm the theory's three predictions (substrate models diverge under adjacency noise, refinement-structured models degrade gracefully, and the mean gate closes under fragmentation) and let us verify the multiplicative-versus-gated mechanism directly. Across fourteen real-world benchmarks spanning traffic, energy, meteorology, and mobility, a single GraFT instantiation establishes new state-of-the-art performance, attaining the best average rank against strong published baselines, and the learned gates reveal where the graph actually helps.
\end{abstract}

\section{Introduction}
\label{sec:intro}

For most of the past decade, spatio-temporal forecasting has converged on a single architectural template. From STGCN~\citep{yu2018stgcn} and DCRNN~\citep{li2018dcrnn} through AGCRN~\citep{bai2020agcrn}, GraphWaveNet~\citep{wu2019graphwavenet}, MTGNN~\citep{wu2020mtgnn}, DGCRN~\citep{li2023dgcrn}, D$^2$STGNN~\citep{shao2022d2stgnn}, STAEformer~\citep{liu2023staeformer}, and most recently MAGE~\citep{ma2025mage}, the leading models share a structural commitment: at every layer, representations are routed through a graph operator that mixes information across sensors. Successive papers refine what the operator computes; where it sits has not changed. We call this role the \emph{substrate}.

\textbf{A structural question.} The substrate is harmless when the adjacency is well-specified, but learned adjacencies routinely contain spurious edges, especially on fragmented sensor networks where the model invents connections that do not exist. Under a perturbed-adjacency model (Section~\ref{sec:method}), we show this noise compounds multiplicatively with every other layer's operator norm, and no scalar lets the optimizer silence a bad layer without discarding the signal it carries. This limitation is structural.

\begin{figure}[t]
\centering
\includegraphics[width=\textwidth]{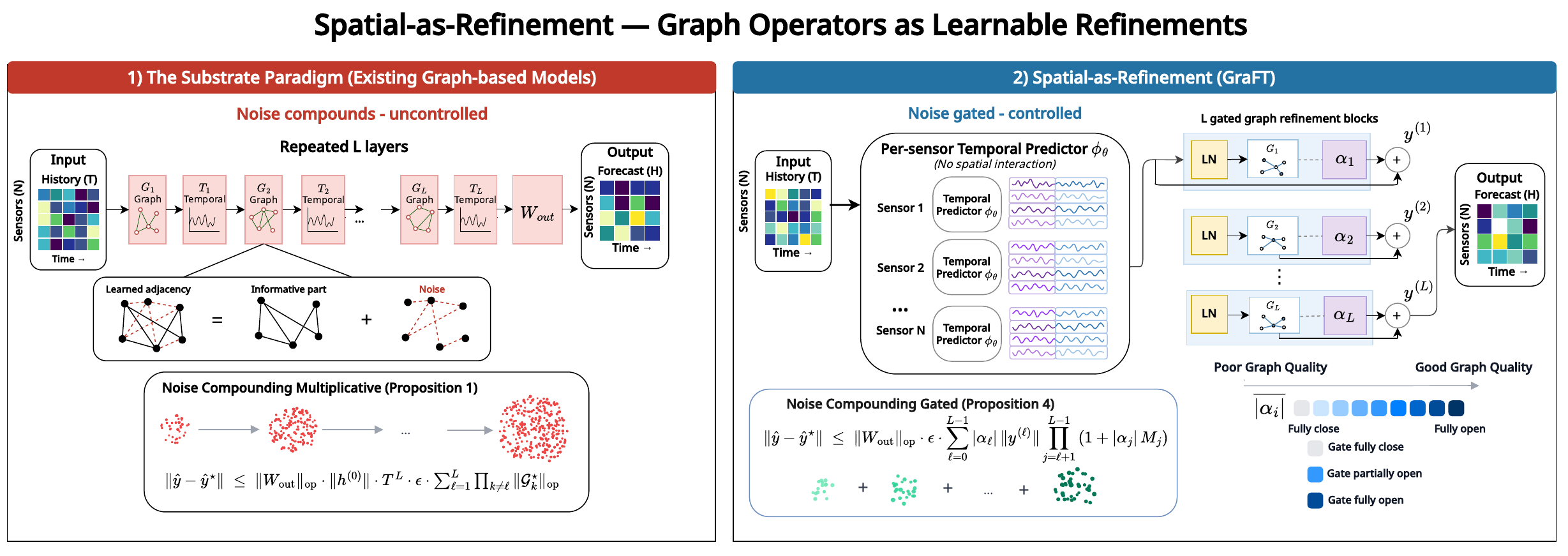}
\caption{\textbf{Spatial-as-refinement vs.\ the substrate paradigm.}
\textbf{Left (substrate):} interleaving the graph operator at every layer lets noise from the learned adjacency compound multiplicatively with depth, with no way to silence one bad layer without losing its signal (Proposition~\ref{prop:substrate}).
\textbf{Right (GraFT):} a per-sensor predictor first produces a complete forecast; a stack of $\alpha$-gated graph blocks then refines it, each gate initialized to zero, with the mean gate tracking graph quality. Noise is confined to a channel gated independently per layer, exactly zero when closed, so the optimizer can silence a bad layer without discarding the temporal baseline (Proposition~\ref{prop:refinement}).}

\vspace{-5pt}
\label{fig:overview}
\end{figure}

\textbf{A structural alternative.} One option is to remove the graph operator entirely, as PatchSTG~\citep{fang2025patchstg} does via geography-based patching, eliminating substrate noise but forgoing relational signal. We instead construct an architecture in which graph operators can always be silenced. A per-sensor temporal predictor first produces a complete forecast, and a small stack of graph blocks refines it through gated residual updates $y \leftarrow y + \alpha \cdot \mathrm{LN}(\mathcal{G}(y))$, where $\mathcal{G}$ is a graph operator that mixes information across sensors, $\mathrm{LN}$ is layer normalization, and $\alpha$ is a learned scalar gate initialized to zero. We call this principle \textbf{spatial-as-refinement} and instantiate it as the \textbf{GraFT} architecture: under the same perturbed-adjacency model, this placement makes the bound exactly zero when gates are closed, with each layer's noise contribution controlled independently. The same operator is therefore a liability or an asset depending only on where it sits.

\textbf{Validation by direct test of the theory.} The theory makes three falsifiable predictions: substrate models degrade under adjacency noise, GraFT degrades gracefully under the same noise, and its mean gate closes as graph quality degrades. We confirm all three in a controlled synthetic task that verifies the multiplicative-versus-gated mechanism directly, and again on four real benchmarks spanning the connectivity spectrum. At full scale, we then evaluate GraFT with three backbones (MLP, PatchTST~\citep{nie2023patchtst}, TSMixer~\citep{chen2023tsmixer}) on fourteen real-world benchmarks spanning traffic, energy, meteorology, and mobility (Section~\ref{sec:realworld}). Against strong published baselines including MAGE and PatchSTG, the PatchTST instantiation attains the best average rank across the suite.

\textbf{Our Contributions include:}
\begin{enumerate}[leftmargin=*,topsep=2pt,itemsep=2pt]
\item We identify substrate-induced noise compounding: a noise bound that grows multiplicatively with depth in existing graph-based forecasters (Proposition~\ref{prop:substrate}).
\item We propose \textbf{spatial-as-refinement}, where graph operators contribute only through $\alpha$-gated residual updates to a complete per-sensor prediction, and prove this yields a bound that is exactly zero when gates are closed, with each layer's contribution controlled independently (Proposition~\ref{prop:refinement}).
\item We instantiate this principle as the \textbf{GraFT} architecture, whose mean learned gate serves as a per-dataset diagnostic of graph quality.
\item We validate the theory's predictions synthetically and on real data, and achieve state-of-the-art performance against strong baselines across fourteen real-world benchmarks spanning four domains.
\end{enumerate}

\section{Related Work}
\label{sec:related}

\textbf{Substrate models.} Most spatio-temporal forecasters follow the substrate paradigm, routing the graph operator through every layer, often within a residual connection that alone provides no silencing mechanism (Appendix~\ref{app:related}). STGCN and DCRNN fuse graph convolution with temporal convolutions or recurrences; GraphWaveNet, AGCRN, MTGNN, and DGCRN make the adjacency adaptive or dynamic; D$^2$STGNN and STAEformer add decoupling or attention; and MAGE, BigST~\citep{han2024bigst}, and GSNet~\citep{kong2025gsnet} target the same substrate role more efficiently.

\textbf{Graph-free and two-stage models.} A graph-free line, including STID~\citep{shao2022stid}, RPMixer~\citep{yeh2024rpmixer}, and PatchSTG (spatial via patching, not adjacency), trades away relational signal for robustness on fragmented networks. GraFT keeps that signal available and lets the learned gate decide when it helps. A two-stage line decouples spatial and temporal computation via pretraining (STEP~\citep{shao2022step}), structure learning (GTS~\citep{shang2021gts}), error calibration (ResCAL~\citep{kim2022rescal}), or graph-free stacking (N-BEATS~\citep{oreshkin2020nbeats}). However, STEP and GTS still feed a substrate GNN, ResCAL corrects a finished forecaster's outputs post hoc with a substrate estimator driven by its past errors, and N-BEATS has no cross-sensor path. GraFT instead trains a complete forecast and its gated graph refinement jointly, refining latents with no error feedback.

\textbf{Gated residuals and temporal backbones.} Gated residual methods such as ReZero~\citep{bachlechner2021rezero} and LayerScale~\citep{touvron2021cait} gate all residual branches uniformly as optimization aids for depth, and STUGN~\citep{bentsen2023stugn} gates graph blocks that carry the whole spatio-temporal computation atop a persistence baseline. GraFT's gate instead selects the cross-sensor branch of an already-complete forecast, leaving a full temporal forecaster when closed and giving a direct graph-quality readout. Temporal backbones PatchTST and TSMixer, which we adopt as GraFT's predictor $\phi_\theta$ (Section~\ref{sec:realworld}), offer no cross-sensor mechanism at all. Across these lines, GraFT's distinguishing combination is a complete per-sensor forecast refined by jointly trained, gated graph blocks. Appendix~\ref{app:related} gives the full discussion.

\section{Methodology}
\label{sec:method}

\subsection{Setup}
\label{sec:setup}

Let $\mathcal{V} = \{1, \dots, N\}$ index $N$ sensors, and let $x_{t,i} \in \mathbb{R}^{C_{\mathrm{in}}}$ denote the observation at sensor $i$ at time $t$. We do not assume access to a physical adjacency matrix; any spatial dependence must be learned from data. Given an input window of length $T$, the forecasting problem is to learn
\begin{equation}
f : \mathbb{R}^{T \times N \times C_{\mathrm{in}}} \to \mathbb{R}^{H \times N \times C_{\mathrm{out}}}, \qquad \hat{y} = f(x_{t-T+1:t}).
\end{equation}
We call a map $\phi_\theta : \mathbb{R}^{T \times C_{\mathrm{in}}} \to \mathbb{R}^{H \times d}$ a predictor if it operates per sensor with no cross-sensor interaction, and a linear map $\mathcal{G} : \mathbb{R}^{N \times d} \to \mathbb{R}^{N \times d}$ a graph operator if it mixes information across sensors. $\|\cdot\|$ denotes the $\ell_\infty$ norm on signals (the largest absolute entry over sensors, horizons and latent dimensions), and $\|\cdot\|_{\mathrm{op}}$ the operator norm it induces on cross-sensor maps. For a $\mathcal{G}$ with non-negative weights, $\|\mathcal{G}\|_{\mathrm{op}}$ is its largest row sum. We use this norm because, for our graph operator, it has a bound that can be computed directly from the learned weights (Lemma~\ref{lem:nonexpansive}). $\mathrm{LN}(\cdot)$ denotes layer normalization. Our central argument concerns neither what $\phi_\theta$ nor what $\mathcal{G}$ computes, but where the graph operator is placed relative to the predictor.
\subsection{The Substrate Paradigm and Multiplicative Noise Compounding}
\label{sec:substrate}

Existing graph-based spatio-temporal forecasters share a structural commitment we call the \textbf{substrate paradigm}: at every layer $\ell = 1, \dots, L$, representations are mixed through a graph operator $\mathcal{G}_\ell$ interleaved with a temporal operator $\mathcal{T}_\ell$,
\begin{equation}
h^{(\ell)} = \mathcal{T}_\ell\!\left(\mathcal{G}_\ell\!\left(h^{(\ell-1)}\right)\right), \qquad h^{(0)} = \mathrm{Embed}(x), \qquad \hat{y} = W_{\mathrm{out}}\, h^{(L)}.
\end{equation}
To make this limitation precise, we adopt a \textbf{perturbed-adjacency model}: at each layer, the learned graph operator decomposes as
\begin{equation}
\mathcal{G}_\ell = \mathcal{G}_\ell^\star + \mathcal{N}_\ell, \qquad \|\mathcal{N}_\ell\|_{\mathrm{op}} \leq \epsilon,
\end{equation}
where $\mathcal{G}_\ell^\star$ is the informative part of the learned operator and $\mathcal{N}_\ell$ collects its spurious or uninformative edges. Let $\hat{y}^\star$ be the prediction obtained when every $\mathcal{G}_\ell$ is replaced by $\mathcal{G}_\ell^\star$. As is standard in perturbation analysis, we treat each $\mathcal{T}_\ell$ as a bounded linear operator. Appendix~\ref{app:ln-ext} extends the refinement bound to LayerNorm and the feed-forward network (FFN) of the deployed block, and Appendix~\ref{app:synthetic-mechanistic} tests both the linear path and the full network.

\begin{proposition}[Substrate multiplicative noise bound]
\label{prop:substrate}
Assume $\mathcal{T}_\ell, \mathcal{G}_\ell^\star, W_{\mathrm{out}}$ are bounded linear operators, and write $T = \max_k \|\mathcal{T}_k\|_{\mathrm{op}}$, $G = \max_k \|\mathcal{G}_k^\star\|_{\mathrm{op}}$. Then
\begin{equation}
\left\| \hat{y} - \hat{y}^\star \right\| \;\leq\; \|W_{\mathrm{out}}\|_{\mathrm{op}} \cdot \|h^{(0)}\| \cdot T^{L} \cdot \epsilon \cdot \sum_{\ell=1}^{L} \prod_{k \neq \ell} \|\mathcal{G}_k^\star\|_{\mathrm{op}} \;+\; O(\epsilon^2),
\label{eq:substrate-bound}
\end{equation}
whose leading term is $O\!\left(L \epsilon \cdot T^L G^{L-1}\right)$.
\end{proposition}

\emph{Proof} in Appendix~\ref{app:proof-substrate}, by a first-order expansion of the operator product.

Two consequences follow. \textbf{(i) Multiplicative compounding:} each term contains a product of $L-1$ graph operator norms, so noise at any layer is amplified by every other layer; the $O(\epsilon^2)$ remainder only adds further such products. \textbf{(ii) No silencing:} suppressing $\mathcal{N}_\ell$ requires shrinking $\mathcal{G}_\ell$ as a whole, which also removes the informative part $\mathcal{G}_\ell^\star$.

\subsection{Spatial-as-Refinement and Gated Noise Bound}
\label{sec:refinement}

We propose a different structural commitment we call \textbf{spatial-as-refinement}. A per-sensor temporal predictor $\phi_\theta$ first produces a complete forecast trajectory in latent space, computed independently per sensor:
\begin{equation}
y^{(0)}_{:,i} = \phi_\theta\!\left(x_{t-T+1:t,\, i}, \, e_i\right) \in \mathbb{R}^{H \times d}, \quad i = 1, \dots, N,
\end{equation}
where $e_i$ aggregates calendar and node embeddings. The collection $y^{(0)} \in \mathbb{R}^{H \times N \times d}$ is a complete prediction, computed without any cross-sensor interaction. Spatial information enters only through a sequence of $L$ $\alpha$-gated residual refinements:
\begin{equation}
y^{(\ell+1)} = y^{(\ell)} + \alpha_\ell \cdot \mathrm{LN}\!\left(\mathcal{G}_\ell\!\left(y^{(\ell)}\right)\right), \qquad \ell = 0, \dots, L-1,
\label{eq:refinement-update}
\end{equation}
where each $\alpha_\ell \in \mathbb{R}$ is a learned scalar initialized to zero. The final prediction adds a persistence skip from the last observed value:
\begin{equation}
\hat{y} = W_{\mathrm{out}} \, y^{(L)} + x_{t,\,\cdot,\,\mathrm{val}}.
\end{equation}
The defining structural choice is that $\phi_\theta$ alone produces a complete trajectory; $\{\mathcal{G}_\ell\}$ only adjust it. Two properties of the FFN-free recursion in \eqref{eq:refinement-update} follow immediately.

\begin{proposition}[Identity at initialization]
\label{prop:init}
With $\alpha_\ell = 0$ for all $\ell$, GraFT reduces exactly to a per-sensor temporal forecaster, $\hat{y} = W_{\mathrm{out}}\, \phi_\theta(x) + x_{t,\,\cdot,\,\mathrm{val}}$.
\end{proposition}

\begin{proof}
By induction on $\ell$, $\alpha_\ell = 0$ implies $y^{(\ell+1)} = y^{(\ell)}$. Therefore $y^{(L)} = y^{(0)} = \phi_\theta(x)$.
\end{proof}

\begin{proposition}[Additive decomposition]
\label{prop:decomp}
For any parameter setting,
\begin{equation}
\hat{y} = \underbrace{W_{\mathrm{out}} \, \phi_\theta(x) + x_{t,\,\cdot,\,\mathrm{val}}}_{\textit{temporal baseline}} \;+\; \underbrace{W_{\mathrm{out}} \sum_{\ell=0}^{L-1} \alpha_\ell \cdot \mathrm{LN}\!\left(\mathcal{G}_\ell\!\left(y^{(\ell)}\right)\right)}_{\textit{spatial correction}}.
\end{equation}
\end{proposition}

\begin{proof}
Unrolling the recursion gives $y^{(L)} = y^{(0)} + \sum_{\ell} \alpha_\ell \mathrm{LN}(\mathcal{G}_\ell(y^{(\ell)}))$. Applying $W_{\mathrm{out}}$ and adding the persistence skip yields the claim.
\end{proof}

Proposition~\ref{prop:init} means the optimizer starts from a strong temporal baseline, so any $\alpha_\ell$ must earn its keep by reducing the loss. Proposition~\ref{prop:decomp} makes the contribution directly inspectable: $\|\alpha_\ell \cdot \mathrm{LN}(\mathcal{G}_\ell(y^{(\ell)}))\|$ measures how much layer $\ell$'s refinement contributed. As in Section~\ref{sec:substrate}, the bound below is stated for the linear refinement path (the operator product without LayerNorm).

\begin{proposition}[Refinement gated noise bound]
\label{prop:refinement}
Under the perturbed-adjacency model $\mathcal{G}_\ell = \mathcal{G}_\ell^\star + \mathcal{N}_\ell$ with $\|\mathcal{N}_\ell\|_{\mathrm{op}} \leq \epsilon$, for all $\epsilon \geq 0$, the noise contribution to the (LayerNorm-free) GraFT prediction satisfies the bound
\begin{equation}
\left\| \hat{y} - \hat{y}^\star \right\| \;\leq\; \|W_{\mathrm{out}}\|_{\mathrm{op}} \cdot \epsilon \cdot \sum_{\ell=0}^{L-1} |\alpha_\ell|\, \|y^{(\ell)}\| \prod_{j=\ell+1}^{L-1}\!\left(1 + |\alpha_j|\,\|\mathcal{G}_j^\star\|_{\mathrm{op}}\right).
\label{eq:refinement-bound}
\end{equation}
Two corollaries follow:
\begin{itemize}
\item[(a)] \textbf{Zero contamination when gates are closed:} if $\alpha_\ell = 0$ for all $\ell$, the bound is exactly $0$.
\item[(b)] \textbf{Small-gate regime:} let $M_j$ be the constant of Lemma~\ref{lem:nonexpansive}, which is computed from the learned weights. Then $\|\mathcal{G}_j^\star\|_{\mathrm{op}} \leq M_j$ when $\mathcal{G}_j^\star$ is the non-negative informative part of $\mathcal{G}_j$, and $\|\mathcal{G}_j^\star\|_{\mathrm{op}} \leq M_j + \epsilon$ in general (Appendix~\ref{app:gstar-bound}). If all gates satisfy $|\alpha_\ell| \leq \alpha_{\max} \ll 1/M_j$, the product factors collapse to $1 + O(\alpha_{\max})$ and $\left\| \hat{y} - \hat{y}^\star \right\| \leq \|W_{\mathrm{out}}\|_{\mathrm{op}} \cdot \epsilon \cdot \sum_{\ell=0}^{L-1} |\alpha_\ell|\, \|y^{(\ell)}\| + O(\alpha_{\max}^2)$. This describes the model near initialization; trained gates are larger (Section~\ref{sec:ablations}).
\end{itemize}
\end{proposition}

\emph{Proof} in Appendix~\ref{app:proof-refinement}. The key step is the recursion $\delta_{\ell+1} \leq \delta_\ell (1 + |\alpha_\ell|\,\|\mathcal{G}_\ell^\star\|_{\mathrm{op}}) + |\alpha_\ell|\,\epsilon\,\|y^{(\ell)}\|$ for $\delta_\ell = \|y^{(\ell)} - y^{(\ell)\star}\|$. Unlike the substrate expansion, it holds at all orders in $\epsilon$.

\textbf{Comparing the two bounds.} The substrate bound scales with $\prod_{k\neq\ell}\|\mathcal{G}_k^\star\|_{\mathrm{op}}$, a product of norms that no scalar can shrink without removing informative signal. In the refinement bound, every noise term and every graph norm is multiplied by a trainable gate, and setting $\alpha_\ell = 0$ removes layer $\ell$'s noise exactly.

\textbf{Gating alone is not enough.} Suppose the same gate is placed inside the predictor (a \emph{gated substrate}). Once a gate opens, the noise it admits passes through every temporal layer that follows. The bound gains the norms $\|\mathcal{T}_k\|_{\mathrm{op}}$ of those layers, and the additive decomposition of Proposition~\ref{prop:decomp} no longer holds (Appendix~\ref{app:gsub}). In GraFT, graph noise never enters the predictor.

\textbf{The deployed block.} With LayerNorm and the FFN, the bound keeps its form and gains their Lipschitz constants as extra factors. It is still exactly zero when the gates close (Appendix~\ref{app:ln-ext}).

The bound above is a theoretical guarantee; we empirically verify, in Sections~\ref{sec:synthetic} and~\ref{sec:realworld}, that gradient descent shrinks $\alpha_\ell$ as $\mathcal{G}_\ell$ becomes less informative.

\subsection{The GraFT Architecture}
\label{sec:architecture}

We instantiate the spatial-as-refinement principle as a complete architecture. None of Propositions~\ref{prop:init}--\ref{prop:refinement} depends on the internal form of $\phi_\theta$; they require only that it be a per-sensor predictor producing a complete trajectory. The principle is therefore backbone-agnostic, and we evaluate three instantiations of $\phi_\theta$ in Section~\ref{sec:realworld}.

\textbf{Per-sensor temporal predictor.} The predictor $\phi_\theta$ is any per-sensor map applied independently across nodes with weights shared across the network. Our default instantiation is a three-layer MLP over the flattened input window,
\begin{equation}
\phi_\theta(x_i, e_i) = W_3 \, \sigma\!\left(W_2 \, \sigma\!\left(W_1 [\, x_i \,;\, e_{\mathrm{tod}} \,;\, e_{\mathrm{dow}} \,;\, e_{\mathrm{node},i} \,]\right)\right),
\end{equation}
with GELU activations $\sigma$ and time-of-day, day-of-week, and per-node embeddings. We additionally evaluate PatchTST (transformer-based) and TSMixer (MLP-based) backbones in place of the MLP; the refinement stack is identical across all three, isolating the effect of the predictor. Both backbones follow designs made available through the Time-Series-Library~\citep{wu2023timesnet}; full implementation details are given in Appendix~\ref{app:implementation}.

\begin{figure*}[t]
\centering
\includegraphics[width=\textwidth]{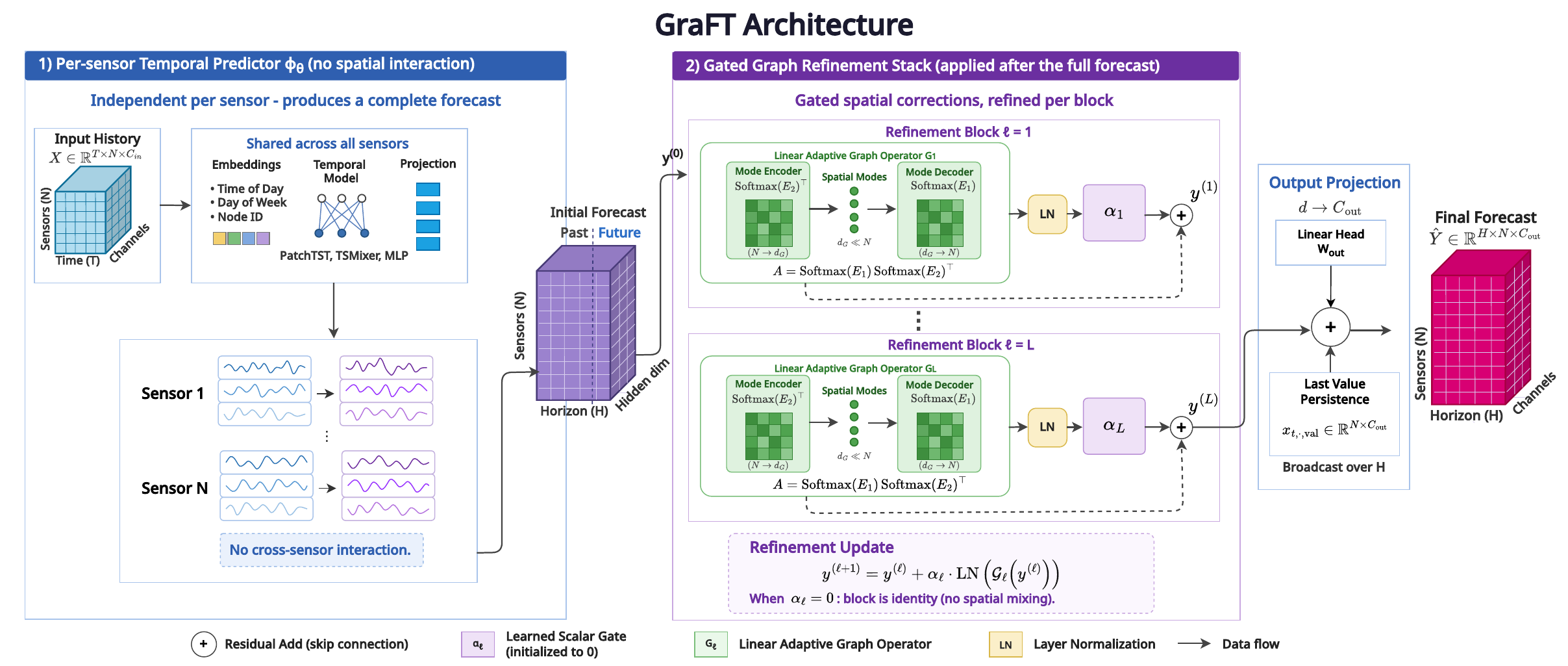}
\caption{\textbf{The GraFT architecture.} A per-sensor temporal predictor $\phi_\theta$ produces a complete forecast $y^{(0)}$ with no cross-sensor interaction; a stack of $L$ $\alpha$-gated graph blocks refines it, each gate initialized to zero; a linear head with a persistence skip gives the final forecast (Proposition~\ref{prop:refinement} analyzes the LayerNorm-free path; full details in Section~\ref{sec:architecture}).}
\label{fig:architecture}
\end{figure*}

\textbf{Linear adaptive graph operator.} Proposition~\ref{prop:refinement} controls contamination only through the gate $\alpha_\ell$ and the norm $\|\mathcal{G}_\ell^\star\|_{\mathrm{op}}$, so the graph operator must have a bounded norm. We therefore route every sensor through a shared bottleneck of $d_G \ll N$ latent spatial modes,
\begin{equation}
\left[\mathcal{G}_\ell(y)\right]_i = \sum_{j=1}^{N} w^{(\ell)}_{ij}\, y_j, \qquad w^{(\ell)}_{ij} = \sum_{k=1}^{d_G} p^{(\ell)}_{ik}\, q^{(\ell)}_{jk} \geq 0,
\label{eq:mixing}
\end{equation}
where $p^{(\ell)}_{i,:} = \mathrm{softmax}(E_{1,\,i,:}^{(\ell)})$ and $q^{(\ell)}_{j,:} = \mathrm{softmax}(E_{2,\,j,:}^{(\ell)})$ are each a distribution over the $d_G$ modes, with factor matrices $E_1^{(\ell)}, E_2^{(\ell)} \in \mathbb{R}^{N \times d_G}$. Because each sensor's routing weights sum to one, the mode loads sum to $N$,
\begin{equation}
c_k^{(\ell)} := \sum_{j=1}^{N} q^{(\ell)}_{jk}, \qquad \sum_{k=1}^{d_G} c_k^{(\ell)} = N,
\label{eq:mode-load}
\end{equation}
so pooling redistributes mass across modes but never creates it. The $N\times N$ adjacency is never formed; the operator is evaluated by associativity,
\begin{equation}
\mathcal{G}_\ell(y) = \mathrm{softmax}\!\left(E_1^{(\ell)}\right) \left( \mathrm{softmax}\!\left(E_2^{(\ell)}\right)^\top y \right).
\label{eq:assoc}
\end{equation}

\begin{lemma}[Bounded mixing]
\label{lem:nonexpansive}
Let $M_\ell := \max_k c_k^{(\ell)}$. The operator in \eqref{eq:assoc} satisfies $\|\mathcal{G}_\ell(y)\|_\infty \leq M_\ell\,\|y\|_\infty$, and its induced $\ell_\infty$ operator norm satisfies $\|\mathcal{G}_\ell\|_{\mathrm{op}} \leq M_\ell \leq N$.
\end{lemma}

\emph{Proof} in Appendix~\ref{app:proof-lemma}.

Lemma~\ref{lem:nonexpansive} bounds every factor $(1 + |\alpha_j|\,\|\mathcal{G}_j^\star\|_{\mathrm{op}})$ in \eqref{eq:refinement-bound} by the gate and the computable mode load: $\|\mathcal{G}_j^\star\|_{\mathrm{op}} \leq M_j$ for the non-negative informative part, and $M_j + \epsilon$ in general (Appendix~\ref{app:gstar-bound}). A refinement step can therefore redistribute the forecast across sensors but cannot amplify it without limit.

\textbf{What the learned graph represents.} Sensor $j$ writes into the $d_G$ modes with weights $q^{(\ell)}_{j,:}$, and sensor $i$ reads from them with weights $p^{(\ell)}_{i,:}$. The weight $w^{(\ell)}_{ij}$ is therefore large exactly when $i$ reads from the modes that $j$ writes to, so the learned matrix $W^{(\ell)} = [w^{(\ell)}_{ij}]$ acts as a soft clustering of sensors. Every $w^{(\ell)}_{ij}$ is positive, but this does not make the graph dense: peaked softmax rows bring $W^{(\ell)}$ close to a block (cluster) graph, while uniform rows give the dense mixer $\tfrac{1}{d_G}\mathbf{1}\mathbf{1}^\top$ (Appendix~\ref{app:density}). Section~\ref{sec:learned-graph} shows that the trained graphs are peaked.

\begin{proposition}[Linear complexity]
\label{prop:complexity}
Evaluating $\mathcal{G}_\ell$ on $y \in \mathbb{R}^{B \times H \times N \times d}$ via the associative form in \eqref{eq:assoc} requires $O(BHN d_G d)$ time and $O(N d_G + BHN d)$ memory; no intermediate scales with $N^2$. Empirical training speed and maximum batch size are reported in Appendix~\ref{sec:efficiency}.
\end{proposition}
\emph{Proof} in Appendix~\ref{app:proof-complexity}.

\textbf{Refinement block.} Each block applies the $\alpha$-gated residual update, optionally followed by a post-graph FFN:
\begin{align}
y^{(\ell+1)} &= y^{(\ell)} + \alpha_\ell \cdot \mathrm{LN}\!\left(\mathcal{G}_\ell(y^{(\ell)})\right), \\
y^{(\ell+1)} &\leftarrow y^{(\ell+1)} + \mathrm{FFN}_\ell\!\left(\mathrm{LN}(y^{(\ell+1)})\right).
\end{align}
The FFN acts on each sensor separately, so at initialization GraFT is exactly a per-sensor forecaster with no cross-sensor mixing. We tune $L \in \{1, 2, 3\}$ per dataset. 

\textbf{Output head.} A linear projection $W_{\mathrm{out}}$ maps the latent dimension $d$ to the output channels, with a persistence skip from the last observed value: $\hat{y} = W_{\mathrm{out}} \, y^{(L)} + x_{t,\,\cdot,\,\mathrm{val}}$.
\subsection{Testable Predictions}
\label{sec:predictions}

Propositions~\ref{prop:substrate} and~\ref{prop:refinement} yield three falsifiable predictions. We test them on synthetic data in Section~\ref{sec:synthetic} and on real data in Sections~\ref{sec:results} and~\ref{sec:ablations}. Graph quality here means the size of the noise: the smaller $\|\mathcal{N}_\ell\|_{\mathrm{op}}$, the better the graph.
\begin{itemize}[leftmargin=*,topsep=2pt,itemsep=1pt]
\item \textbf{P1 (Substrate divergence).} Substrate error stays high and barely depends on whether the graph is informative, because the noise term $O(\epsilon \cdot T^L G^{L-1})$ dominates.
\item \textbf{P2 (Graceful degradation).} As graph quality falls, GraFT's gates close and it falls back toward its temporal baseline (Proposition~\ref{prop:init}).
\item \textbf{P3 (Gate closing).} The mean learned $|\alpha_\ell|$ falls as graph quality falls, because the gate is the architecture's built-in way to suppress $\mathcal{N}_\ell$.
\end{itemize}
\section{Synthetic Verification}
\label{sec:synthetic}

\begin{figure*}[!h]
\centering
\includegraphics[width=\textwidth]{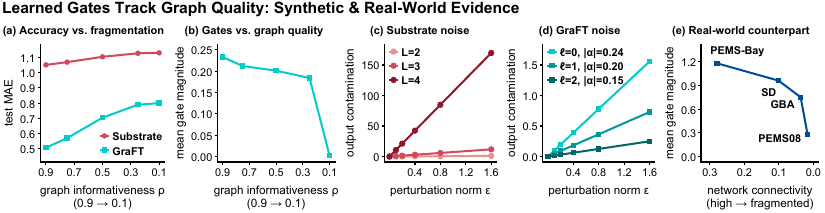}
\caption{The learned gates track graph quality across three lines of evidence. (a)--(b) Synthetic sweep (Section~\ref{sec:synthetic}): substrate MAE stays high and flat across $\rho$ while GraFT degrades gracefully (P1, P2), and the mean gate closes as $\rho \to 0$ (P3). (c)--(d) Mechanistic verification (Appendix~\ref{app:synthetic-mechanistic}): injected noise explodes with substrate depth $L$ (c) but is ordered by each layer's trained gate $|\alpha_\ell|$ under GraFT, with no amplification through the stack (d). This is the multiplicative-versus-gated contrast of Propositions~\ref{prop:substrate} and~\ref{prop:refinement}. (e) The real-world counterpart (Section~\ref{sec:ablations}): mean gate magnitude falls monotonically with connectivity across PEMS-Bay, SD, GBA, and PEMS08.}
\label{fig:synthetic}
\end{figure*}

The synthetic experiments are diagnostic, not evaluative: under controlled conditions that remove confounders, they test predictions P1--P3 and the noise-propagation mechanism of Propositions~\ref{prop:substrate} and~\ref{prop:refinement} directly (Figure~\ref{fig:synthetic}). The goal is not to show that a graph helps (Section~\ref{sec:realworld} does that) but to isolate the consequence of where the graph is placed, holding operator and predictor fixed.

\textbf{Setup.} We generate $N=200$ sensors in $K=4$ communities. Each community carries a forecastable latent signal $s_k(t)$, but each sensor observes it only through a fast oscillating carrier, so a single sensor looks like white noise. Averaging within a community cancels the carriers and recovers $s_k$. Cross-sensor mixing is therefore necessary. A parameter $\rho\in[0,1]$ controls graph informativeness, mapping onto the effective noise norm $\|\mathcal{N}_\ell\|_{\mathrm{op}}$ of Propositions~\ref{prop:substrate} and~\ref{prop:refinement}. We sweep $\rho\in\{0.1,0.25,0.5,0.75,0.9\}$, comparing two architectures at matched budgets that share the same predictor and operator: \textbf{Substrate} (operator at every layer, no gating) and \textbf{GraFT}. Every difference isolates placement and gating. Appendix~\ref{app:synthetic} gives the full construction, model comparison and results.

\textbf{Behavioral predictions (Figure~\ref{fig:synthetic}a--b).} The substrate is strictly dominated: its MAE stays high and barely responds to $\rho$, routed entirely through a noise-compounding channel the architecture cannot suppress (P1). GraFT, on the identical operator, degrades gracefully as $\rho \to 0$, falling back toward the temporal baseline rather than inflating (P2). The mean gate $\overline{|\alpha_\ell|}$ tracks graph quality, closing as the graph fragments (P3). It is a learned diagnostic, not a tuned hyperparameter. The gap between the two curves is the clearest illustration of the spatial-as-refinement claim: the same operator is a liability or an asset depending only on where it sits.

\textbf{Measuring the noise.} The data-generating process fixes the ideal operator: $\mathcal{G}^\star_{ij} = 1/50$ within a community and $0$ otherwise. We can therefore measure the noise of a trained model directly as $\mathcal{N}_\ell = P_\ell - \mathcal{G}^\star$, where $P_\ell$ is the row-normalized learned graph. As $\rho$ rises from $0.1$ to $0.9$, the measured noise $\|\mathcal{N}_\ell\|_\infty$ falls from $1.61$ to $0.32$ and the mean gate rises from $0.002$ to $0.233$. So $\rho$ controls a measured $\|\mathcal{N}_\ell\|$, and the gate tracks it, as Proposition~\ref{prop:refinement} predicts (Table~\ref{tab:learned-graph}a; Appendix~\ref{app:synthetic-behavioral}).

\textbf{Mechanistic verification (Figure~\ref{fig:synthetic}c--d).} The results above confirm the predicted consequences. To confirm the mechanism directly, we inject a perturbation of known norm $\epsilon$ into a linear probe path (temporal operators set to identity, LayerNorm and FFN removed). This path realizes exactly the operator products that Propositions~\ref{prop:substrate} and~\ref{prop:refinement} bound. Substrate contamination grows linearly in $\epsilon$ but explodes with depth (the multiplicative $\prod_k\|\mathcal{G}^\star_k\|_{\mathrm{op}}$ scaling), whereas GraFT contamination is linear in $\epsilon$ and ordered by each layer's trained gate, with no amplification through the stack (the gated bound of Proposition~\ref{prop:refinement}). This multiplicative-versus-gated contrast is the central empirical evidence for the paper's theory. Full sweeps and exact values are in Appendix~\ref{app:synthetic}, and Section~\ref{sec:realworld} tests whether the mechanism persists under real-world conditions. The same contrast holds in the full network, with LayerNorm and the FFN active. A refinement model without gates further separates the effect of placement from that of gating (Appendix~\ref{app:synthetic-mechanistic}).

\section{Real-World Evaluation}
\label{sec:realworld}
We evaluate GraFT across fourteen spatio-temporal benchmarks spanning four domains: traffic (the four LargeST splits~\citep{liu2023largest}, with 716 (SD), 2{,}352 (GBA), 3{,}834 (GLA) and 8{,}600 (CA) sensors, the PEMS series PEMS03/04/07/08~\citep{song2020stsgcn}, and PEMS-Bay~\citep{li2018dcrnn}), energy (UrbanEV~\citep{li2025urbanev}, Electricity~\citep{trindade2015electricity}), meteorology (KnowAir~\citep{wang2020pm25gnn}, China City Air Quality~\citep{chen2023gagnn}), and mobility (Shanghai Mobile~\citep{li2022profitaware}). The selection spans network sizes from under 200 to over 8{,}000 sensors and graph connectivity from well-connected metropolitan networks to severely fragmented highway corridors. Full dataset descriptions are in Appendix~\ref{app:datasets}.

\subsection{Setup}
\label{sec:setup-real}
All datasets are split chronologically $6{:}2{:}2$ into train, validation and test sets. Input and horizon lengths are 12 steps for traffic and 24 for the other domains. We report MAE, RMSE and MAPE; preprocessing and hyperparameters are in Appendix~\ref{app:implementation}. We compare against the strongest published baselines: classical GNNs (DGCRN, AGCRN, GraphWaveNet, MTGNN), two-stage methods (GTS), linear/MLP methods (STID), efficient adaptive-graph methods (BigST), transformer-based methods (STWave~\citep{fang2023stwave}, STAEformer, D$^2$STGNN, PatchSTG), and a mixture-of-experts method (MAGE). Each baseline is run from its official implementation with the hyperparameters and training settings published by its authors. The principle is backbone-agnostic, so we report three instantiations of $\phi_\theta$ (MLP, transformer-based PatchTST and MLP-based TSMixer) with the same refinement stack across all three.

\subsection{Results}
\label{sec:results}

Table~\ref{tab:main} reports MAE across all fourteen benchmarks; full RMSE and MAPE results appear in Appendix~\ref{app:full-results}. A single GraFT instantiation leads on the majority of benchmarks, and the best instantiation (PatchTST backbone) achieves the lowest average rank ($1.50$) across the suite, with eight outright wins.

\begin{table*}[hbtp]
\caption{\textbf{Main results (MAE, mean of 5 seeds).} \best{Best} (red) and \second{second best} (blue) per benchmark; ``/'' = not reported due to missing latitude/longitude metadata; ``--'' = out-of-memory even at the minimum batch size. \#Wins/AvgRank are computed over all benchmarks (lower rank is better). The three GraFT rows share an identical refinement stack, differing only in $\phi_\theta$. Full table in Appendix~\ref{app:full-results}.}
\label{tab:main}
\centering
\begin{scriptsize}
\setlength{\tabcolsep}{3pt}
\renewcommand{\arraystretch}{0.95}
\resizebox{\textwidth}{!}{
\begin{tabular}{l|cccc|ccccc|c|cc|cc||cc}
\toprule
\multirow{2}{*}{Model} & \multicolumn{4}{c|}{LargeST} & \multicolumn{5}{c|}{PEMS} & Mob. & \multicolumn{2}{c|}{Meteo.} & \multicolumn{2}{c||}{Energy} & \multirow{2}{*}{\textbf{\#Wins}} & \multirow{2}{*}{\textbf{AvgRank}} \\
\cmidrule{2-5}\cmidrule{6-10}\cmidrule{11-11}\cmidrule{12-13}\cmidrule{14-15}
 & SD & GLA & GBA & CA & 03 & 04 & 07 & 08 & Bay & ShMob & KnowAir & ChinaAir & UrbanEV & Elec & & \\
\midrule
GraFT (PatchTST) & \second{16.64} & \second{19.23} & \best{19.09} & \best{17.78} & \best{14.34} & \best{18.14} & \best{18.90} & \second{13.79} & \best{1.54} & \second{0.386} & 15.58 & \second{17.94} & \best{3.81} & \best{172.4} & \best{8} & \best{1.50} \\
GraFT (MLP) & 16.72 & 19.37 & \second{19.51} & \second{17.87} & \second{14.53} & \second{18.20} & \second{19.22} & 13.87 & \second{1.57} & \best{0.383} & \second{15.46} & \best{17.88} & 3.97 & \second{177.8} & \second{2} & \second{2.21} \\
GraFT (TSMixer) & 17.02 & 20.12 & 20.35 & 18.74 & 14.87 & 18.38 & 19.54 & 14.26 & 1.58 & \second{0.386} & \best{15.20} & 17.97 & 3.94 & 182.2 & 1 & 4.29 \\
\midrule
MAGE & \best{16.35} & 19.74 & 19.84 & 18.28 & 14.66 & 18.25 & 19.63 & 13.93 & 1.59 & 0.395 & 16.65 & 18.86 & \second{3.88} & 181.0 & 1 & 4.43 \\
PatchSTG & 16.98 & \best{19.19} & 19.67 & 17.99 & / & / & / & / & 1.61 & 0.389 & 16.54 & 19.06 & 4.74 & / & 1 & 5.44 \\
STAEformer & 19.02 & -- & 21.30 & -- & 15.27 & 18.78 & 20.09 & 14.17 & 1.65 & -- & 16.49 & 19.01 & 4.61 & 200.5 & 0 & 9.55 \\
GWNet & 18.07 & 20.37 & 20.83 & 19.75 & 14.76 & 18.81 & 19.92 & 14.20 & 1.61 & 0.398 & 15.80 & 18.74 & 4.50 & 200.3 & 0 & 7.64 \\
DGCRN & 17.79 & -- & 20.53 & -- & 15.09 & 18.68 & 20.24 & 14.34 & 1.64 & -- & 21.11 & 21.87 & 7.09 & 250.3 & 0 & 10.73 \\
D$^2$STGNN & 17.13 & -- & 21.13 & -- & 14.84 & 18.61 & 20.33 & 14.36 & 1.62 & -- & 15.96 & 18.82 & 4.31 & 233.2 & 0 & 7.91 \\
STWave & 17.64 & 20.22 & 20.56 & 20.67 & 14.89 & 18.69 & 20.11 & \best{13.74} & 1.65 & -- & 16.46 & 20.26 & 4.30 & 190.1 & 1 & 7.54 \\
BigST & 17.68 & 20.98 & 21.15 & 19.32 & 15.30 & 18.42 & 20.31 & 14.19 & 1.65 & 0.394 & 17.02 & 18.67 & 4.78 & 187.0 & 0 & 8.71 \\
STID & 18.03 & 20.40 & 20.65 & 19.04 & 15.37 & 18.29 & 19.54 & 14.19 & 1.70 & 0.393 & 16.68 & 20.54 & 4.42 & 188.9 & 0 & 8.57 \\
AGCRN & 18.39 & 20.26 & 20.69 & -- & 15.60 & 19.25 & 20.40 & 15.54 & 1.65 & -- & 17.53 & 19.57 & 8.39 & 211.5 & 0 & 12.08 \\
MTGNN & 18.21 & 21.75 & 21.48 & 19.91 & 15.31 & 19.20 & 20.97 & 15.22 & 1.63 & 0.394 & 16.08 & 19.62 & 4.74 & 201.3 & 0 & 10.64 \\
GTS & 18.34 & -- & 22.06 & -- & 14.99 & 20.33 & 21.34 & 15.40 & 1.67 & 0.405 & 17.66 & 19.82 & 4.41 & 241.1 & 0 & 12.25 \\
\bottomrule
\end{tabular}
}
\end{scriptsize}
\end{table*}

\textbf{Traffic.} On LargeST, GraFT has the best MAE on GBA (ahead of the adjacency-free PatchSTG at $19.67$) and on CA. It is within $0.04$ of PatchSTG on GLA and second to MAGE on SD ($16.64$ vs.\ $16.35$). On the PEMS series, GraFT achieves the best MAE on PEMS03, PEMS04, PEMS07, and PEMS-Bay, and is second on PEMS08 ($13.79$, $0.05$ behind STWave's $13.74$). 

\textbf{Other domains.} GraFT consistently leads on Shanghai Mobile, KnowAir, China City Air Quality, UrbanEV, and Electricity. The largest gain over the best baseline is on Electricity, where GraFT (PatchTST) reaches MAE $172.4$ against MAGE's $181.0$ ($\sim$$5\%$ reduction).

\textbf{Every backbone benefits.} The three GraFT backbones take the top three average ranks ($1.50$, $2.21$, and $4.29$; the best baseline, MAGE, has $4.43$), so the gains do not hinge on one predictor. Adding the refinement stack improves every backbone on all 14 benchmarks. Mean MAE falls by $4.3\%$ (PatchTST), $4.2\%$ (MLP) and $3.6\%$ (TSMixer), and the average ranks improve from $6.86$, $7.43$ and $8.93$ to $1.50$, $2.21$ and $4.29$ (Appendix~\ref{app:standalone}).

\subsection{Ablations and Learned Gates on Real Data}
\label{sec:ablations}

\textbf{Setup.} We ablate the refinement and its gate on four benchmarks ordered by connectivity (Appendix~\ref{app:connectivity}). \emph{No graph} removes the refinement layers, leaving the predictor of Proposition~\ref{prop:init}. \emph{No gating} fixes $\alpha_\ell = 1$, so no layer can be silenced. \emph{Identity graph} sets $\mathcal{G}(y)=y$, keeping the gate, LayerNorm and FFN but removing cross-sensor mixing.

\begin{table}[!htb]
\centering
\footnotesize
\caption{\textbf{Ablations across the connectivity spectrum (MAE, mean of 5 seeds, PatchTST instantiation).} For each benchmark we report network connectivity, the trained mean gate magnitude $\overline{|\alpha_\ell|}$, the full GraFT model, and three ablations: \emph{no graph}, \emph{no gating}, and \emph{identity graph}. $\Delta\%$ columns give the MAE increase over full GraFT. Datasets are ordered from most to least connected.}
\label{tab:ablation}
\setlength{\tabcolsep}{5pt}
\begin{tabular}{l|cc|c|cc|cc|cc}
\toprule
\multirow{2}{*}{Dataset} & \multirow{2}{*}{Connectivity} & \multirow{2}{*}{$\overline{|\alpha_\ell|}$} & \multirow{2}{*}{GraFT} & \multicolumn{2}{c|}{No graph} & \multicolumn{2}{c|}{No gating} & \multicolumn{2}{c}{Identity graph} \\
 & & & & MAE & $\Delta\%$ & MAE & $\Delta\%$ & MAE & $\Delta\%$ \\
\midrule
PEMS-Bay & $0.280$ & $1.18$ & $1.54$ & $1.60$ & $3.9$ & $1.58$ & $2.6$ & $1.59$ & $3.2$ \\
SD       & $0.101$ & $0.96$ & $16.64$ & $17.61$ & $5.8$ & $17.11$ & $2.8$ & $17.39$ & $4.5$ \\
GBA      & $0.037$ & $0.75$ & $19.09$ & $20.06$ & $5.1$ & $19.47$ & $2.0$ & $19.78$ & $3.6$ \\
PEMS08   & $0.017$ & $0.28$ & $13.79$ & $14.28$ & $3.6$ & $14.00$ & $1.5$ & $14.08$ & $2.1$ \\
\bottomrule
\end{tabular}
\end{table}

\textbf{The graph carries signal.} Removing the graph increases MAE on every benchmark (Table~\ref{tab:ablation}), so it adds information that the per-sensor predictor cannot recover. The identity graph keeps the block's capacity but recovers only $17$--$41\%$ of that gap. Most of the gain therefore comes from cross-sensor mixing, not from added capacity.

\textbf{The gate helps, and it tracks connectivity.} Forcing the gates open ($\alpha_\ell=1$) increases MAE on every benchmark, by $1.5$--$2.8\%$, a cost only loosely ordered by connectivity. The trained mean gate $\overline{|\alpha_\ell|}$, in contrast, falls monotonically with connectivity. Connectivity is a property of the physical network, which the model never sees. We use it as an external proxy for graph quality (Appendix~\ref{app:connectivity}).

\textbf{Placement alone matches or beats gating.} Table~\ref{tab:gsub-main} crosses placement with gating. Without gates, a substrate is worse than using no graph at all. Gates repair this, but refinement with its gates fixed open already matches or beats the gated substrate on all five datasets with both the MLP and PatchTST backbones. Full GraFT beats it in every case, by $1.7$--$3.0\%$ MAE (Appendix~\ref{app:gsub-exp}).

\begin{table}[!htb]
\centering
\footnotesize
\caption{\textbf{Placement $\times$ gating on the MLP backbone} (test MAE, mean of 5 seeds). A substrate applies the graph between the predictor's layers; refinement applies it after the complete forecast. Gates are either fixed open ($\alpha=1$) or learned from zero (gated).}
\label{tab:gsub-main}
\setlength{\tabcolsep}{5pt}
\begin{tabular}{l|c|cc|cc}
\toprule
 & & \multicolumn{2}{c|}{Substrate} & \multicolumn{2}{c}{Refinement} \\
Dataset & No graph & $\alpha=1$ & Gated & $\alpha=1$ & Gated (GraFT) \\
\midrule
PEMS-Bay & $1.62$ & $1.66$ & $1.60$ & $1.60$ & $\mathbf{1.57}$ \\
PEMS03 & $15.37$ & $15.60$ & $14.92$ & $14.88$ & $\mathbf{14.53}$ \\
SD & $17.68$ & $18.14$ & $17.24$ & $17.16$ & $\mathbf{16.72}$ \\
GBA & $20.18$ & $20.91$ & $19.85$ & $19.79$ & $\mathbf{19.51}$ \\
PEMS08 & $14.32$ & $14.52$ & $14.11$ & $14.06$ & $\mathbf{13.87}$ \\
\bottomrule
\end{tabular}
\end{table}

\subsection{Structure of the Learned Graph}
\label{sec:learned-graph}

\begin{table}[!htb]
\centering
\footnotesize
\caption{\textbf{Structure of the learned graph.} (a) Synthetic data, where the ideal operator $\mathcal{G}^\star$ is known. In-community share: off-diagonal weight inside the true community (random: $0.246$). (b) Real data (PatchTST backbone). Eff.\ nbrs: effective number of neighbors, as \% of $N$. ${\le}3$ hops: share of each sensor's ten strongest neighbors within three road hops (random in parentheses). Last four columns: test MAE, where uniform and permuted $W$ replace the learned graph at test time.}
\label{tab:learned-graph}
\setlength{\tabcolsep}{4pt}
\textbf{(a) Synthetic: learned graph vs.\ the ideal operator}\\[2pt]
\begin{tabular}{l|ccccc}
\toprule
$\rho$ & $0.10$ & $0.25$ & $0.50$ & $0.75$ & $0.90$ \\
\midrule
In-community share & $0.248$ & $0.412$ & $0.684$ & $0.831$ & $0.894$ \\
Measured noise $\|\mathcal{N}_\ell\|_\infty$ & $1.61$ & $1.18$ & $0.64$ & $0.41$ & $0.32$ \\
Mean gate $\overline{|\alpha_\ell|}$ & $0.002$ & $0.184$ & $0.201$ & $0.212$ & $0.233$ \\
Test MAE & $0.800$ & $0.790$ & $0.705$ & $0.571$ & $0.508$ \\
\bottomrule
\end{tabular}\\[6pt]
\textbf{(b) Real data: concentration, road alignment and test-time controls}\\[2pt]
\begin{tabular}{l|cc|cccc}
\toprule
Dataset & Eff.\ nbrs & ${\le}3$ hops (\%) & GraFT & No graph & Uniform $W$ & Permuted $W$ \\
\midrule
PEMS-Bay & $4.2\%$ & $79.2$ ($7.8$) & $1.54$ & $1.60$ & $1.60$ & $1.66$ \\
SD & $3.8\%$ & $74.8$ ($5.2$) & $16.64$ & $17.61$ & $17.58$ & $18.23$ \\
GBA & $2.1\%$ & $68.5$ ($3.1$) & $19.09$ & $20.06$ & $20.01$ & $20.64$ \\
PEMS08 & $4.9\%$ & $83.1$ ($12.4$) & $13.79$ & $14.28$ & $14.25$ & $14.51$ \\
\bottomrule
\end{tabular}
\end{table}

We now test whether the learned $W$ is a meaningful graph or a generic dense mixer.

\textbf{Synthetic data: the learned graph moves toward $\mathcal{G}^\star$.} As $\rho$ grows, the share of learned weight inside the true community rises from chance level ($0.248$) to $0.894$, and the measured noise falls fivefold (Table~\ref{tab:learned-graph}a). The gates open in response, as Proposition~\ref{prop:refinement} predicts.

\textbf{Real data: the learned graph is concentrated and follows the road network.} We analyze the row-normalized graph $\bar W = D^{-1}W$ of the layer with the largest trained gate. The road network is used only for evaluation. Each sensor effectively draws on $2$--$5\%$ of the network, and $69$--$83\%$ of its ten strongest neighbors (excluding itself) lie within three road hops, $7$--$22\times$ the random rate.

\textbf{The gain comes from this specific structure.} At test time we replace $W$ with one of two controls (Table~\ref{tab:learned-graph}b). Uniform mixing with the same total weight removes $94$--$100\%$ of the graph's gain, and a randomly permuted $W$ is worse than no graph. Full statistics are in Appendix~\ref{app:learned-graph-full}.

\section{Conclusion}
\label{sec:conclusion}

Graph-based spatio-temporal forecasters share the substrate paradigm, a structural commitment that lets noise from uninformative adjacency components compound multiplicatively through depth. We proposed \emph{spatial-as-refinement} as a structural alternative: graph operators contribute only through $\alpha$-gated residual updates to a complete forecast, yielding a bound that is exactly zero when gates are closed and controllable, layer by layer, as they open. Instantiated as \textbf{GraFT}, this principle is validated by all three of the theory's predictions under both synthetic and real conditions, and a single instantiation establishes state-of-the-art performance against the strongest published baselines across fourteen real-world benchmarks spanning four domains. The choice was never graph or no graph; it was substrate or refinement. Once the graph refines a complete forecast instead of being interleaved with it, misspecified adjacency no longer forces a multiplicative price.

\subsection*{AI use statement}

LLMs (GPT, Claude) supported LaTeX formatting, prose editing, and debugging of experimental scripts. All theory, algorithm design, and experimental protocols come from the authors. LLM-generated text was reviewed and revised as needed, and at least two authors verified each piece of LLM-generated code before inclusion. The authors are fully responsible for the paper's content.

\subsection*{Ethics statement}

This work proposes a general architectural principle for spatio-temporal forecasting and evaluates it on publicly released benchmarks, all aggregated at the level of sensors, stations, or zones, with no human subjects and no individual-level data. The societal impact is indirect and application-dependent. Improved forecasting could benefit domains such as traffic management, energy planning, and air-quality monitoring, but forecasts can also be over-trusted in consequential decisions, particularly on fragmented or sparsely instrumented networks where graph-based models are least reliable. We view GraFT as a methodological contribution whose real-world impact depends on how carefully downstream systems validate and oversee its predictions.

\subsection*{Reproducibility statement}

Real-data experiments are reproducible from our public repository at \url{https://github.com/vpham47/GraFT}, which contains the three GraFT architectures (MLP, PatchTST, TSMixer), the training and evaluation code, and one configuration per backbone and dataset that fixes the hyperparameters and random seed. Section~\ref{sec:architecture} specifies the architecture, Section~\ref{sec:setup-real} and Appendix~\ref{app:datasets} describe the datasets and chronological splits, and Appendix~\ref{app:implementation} gives the training protocol. Appendix~\ref{app:proofs} contains complete proofs of all formal results, and Appendix~\ref{app:synthetic} details the synthetic study.

\bibliographystyle{iclr2027_conference}
\bibliography{references}

\appendix
\newpage
\appendix
\section{Extended Related Work}
\label{app:related}

Section~\ref{sec:related} summarizes the related work in a single paragraph; this appendix gives the full discussion, organized by theme, that the summary compresses.

\textbf{Substrate spatio-temporal GNNs.} The dominant family of spatio-temporal forecasters follows the substrate template of Section~\ref{sec:substrate}. STGCN and DCRNN couple GCN-style spatial aggregation with temporal convolutions or recurrences; GraphWaveNet, AGCRN, and MTGNN introduce learnable adaptive adjacencies; DGCRN constructs the graph dynamically from inputs; D$^2$STGNN decouples diffusion and inherent signals; STAEformer adds spatio-temporal attention; and MAGE introduces a mixture of kernel-trick experts. All differ in what the graph operator computes but preserve where it acts: at every layer, interleaved with each temporal block. Several of these models (GraphWaveNet, MTGNN, D$^2$STGNN, STAEformer) already wrap their graph operator in a residual or skip connection. This alone does not give the optimizer a silencing mechanism: the residual coefficient is fixed, or, when learnable, entangled with the same weights that carry the informative signal, so suppressing a noisy layer still requires shrinking $\mathcal{G}_\ell^\star$ itself, the ``no silencing mechanism'' fact of Section~\ref{sec:substrate}(ii). What GraFT adds is not the residual topology but a dedicated, zero-initialized scalar $\alpha_\ell$, decoupled from $\mathcal{G}_\ell$'s own weights, that the optimizer can move independently. GraFT departs along this second axis, placing the graph operator after a complete temporal forecast, as refinement instead of substrate.

\textbf{Efficient adaptive graph learning.} A parallel line targets the $N^2$ cost of dense adjacencies: BigST~\citep{han2024bigst} and GSNet~\citep{kong2025gsnet} exploit sparsity, while MAGE's kernel trick avoids materializing the $N \times N$ matrix by factoring the adjacency through low-dimensional node embeddings. GraFT's operator normalizes both embeddings across modes; MAGE's kernel-trick factorization normalizes the second across nodes instead, so the two are reached differently: MAGE treats its row-stochastic form as a low-rank approximation to a full-rank adaptive graph, recovered with a mixture of experts, whereas we derive ours bottom-up from a single requirement, that every sensor route through a shared, capacity-conserving bottleneck (Lemma~\ref{lem:nonexpansive}), so ours is mathematically derived, not approximated. We inherit neither MAGE's approximation framing nor its expert mixing; holding the underlying computation's shape fixed is what lets the synthetic study (Section~\ref{sec:synthetic}) isolate the two differences that remain: placement and $\alpha$-gating.

\textbf{Graph-free spatio-temporal forecasters.} A more recent line argues strong per-node temporal models can match or exceed graph-based methods: STID~\citep{shao2022stid} with a shallow MLP and identity embeddings, RPMixer~\citep{yeh2024rpmixer} with random projection mixing, and PatchSTG with geography-based patching in place of a learned graph. These methods expose the tension GraFT targets (leading performance on fragmented graphs without graph operators) but resolve it by discarding relational signal where the graph is informative. GraFT keeps that signal available and lets the data decide whether to use it.

\textbf{Two-stage forecasting architectures.} A separate line splits forecasting into two explicit stages instead of interleaving spatial and temporal computation at every layer. STEP~\citep{shao2022step} pretrains a masked-autoencoding temporal module and freezes it before a downstream GNN consumes the embeddings, so its first stage is not a forecaster and the graph stays a substrate, and ResCAL~\citep{kim2022rescal} is a post-hoc calibrator, training a residual estimator (itself a graph-convolutional substrate) on a separately trained forecaster's past errors; GraFT differs from both by training predictor and refinement jointly, with refinement acting on latents and no error feedback. GTS~\citep{shang2021gts} jointly trains structure learning and forecasting, but its sampled graph is the adjacency of a DCRNN that mixes across sensors at every step, whereas in GraFT the forecast exists before the graph acts. N-BEATS~\citep{oreshkin2020nbeats} performs graph-free stacking of univariate temporal blocks; GraFT's graph blocks instead run across sensors, correcting a completed forecast.

\textbf{Gated residual methods.} A different line uses learned gates to ease the optimization of deep residual networks. ReZero~\citep{bachlechner2021rezero} and LayerScale~\citep{touvron2021cait} gate residual branches uniformly, as optimization aids for depth: ReZero scales every branch by a zero-initialized scalar, so with all gates closed the network collapses to the identity, and LayerScale scales each channel of every branch by a small learned diagonal. GraFT keeps the zero-initialized scalar but gates selectively: only the cross-sensor branch, so closing every gate leaves a complete temporal forecaster (Proposition~\ref{prop:init}). STUGN~\citep{bentsen2023stugn} gates graph blocks that carry the whole spatio-temporal computation atop a persistence baseline, so a fully closed STUGN leaves only persistence, whereas in GraFT the forecast is complete before the graph acts, so its gates isolate the cross-sensor channel, bound the contamination (Proposition~\ref{prop:refinement}), and read out how much the graph helps.

\textbf{Temporal-only forecasting backbones.} GraFT inherits its per-sensor predictor from time-series forecasters showing that a sufficiently expressive shared temporal backbone can compete without architectural specialization; PatchTST's patch-based transformer and TSMixer's all-MLP mixing serve directly as backbones in Section~\ref{sec:realworld}. GraFT uses such a backbone as the foundation $\phi_\theta$ and not the entire model, adding gated spatial refinement on top.  Non-graph multivariate forecasters can also inject cross-series context: CATS~\citep{lu2024cats} constructs auxiliary series from the input as exogenous variables for a simple MLP predictor, capturing inter-series relationships without an adjacency. There, the cross-series signal is built into the predictor's input, whereas GraFT adds it as a gated correction to a complete per-sensor forecast.

\section{Full Statements and Proofs}
\label{app:proofs}

\subsection{Proof of Proposition~\ref{prop:substrate} (Substrate multiplicative noise bound)}
\label{app:proof-substrate}

We restate the bound without the $T = \max_k\|\mathcal{T}_k\|_{\mathrm{op}}$ relaxation, retaining the interleaved temporal factors.

\begin{proposition}[Substrate bound, non-asymptotic form]
\label{prop:substrate-full}
Let $\mathcal{T}_\ell, \mathcal{G}_\ell^\star, W_{\mathrm{out}}$ be bounded linear operators and $\mathcal{G}_\ell = \mathcal{G}_\ell^\star + \mathcal{N}_\ell$ with $\|\mathcal{N}_\ell\|_{\mathrm{op}} \le \epsilon$. Write the noise-free output $\hat{y}^\star = W_{\mathrm{out}}\prod_{\ell=L}^{1}(\mathcal{T}_\ell \mathcal{G}_\ell^\star)\,h^{(0)}$. Then
\begin{equation}
\bigl\|\hat{y}-\hat{y}^\star\bigr\|
\;\le\;
\|W_{\mathrm{out}}\|_{\mathrm{op}}\,\|h^{(0)}\|
\sum_{\ell=1}^{L}
\Bigl(\textstyle\prod_{k>\ell}\|\mathcal{T}_k\|_{\mathrm{op}}\|\mathcal{G}_k^\star\|_{\mathrm{op}}\Bigr)
\,\|\mathcal{T}_\ell\|_{\mathrm{op}}\,\epsilon\,
\Bigl(\textstyle\prod_{k<\ell}\|\mathcal{T}_k\|_{\mathrm{op}}\|\mathcal{G}_k^\star\|_{\mathrm{op}}\Bigr)
\;+\; O(\epsilon^2).
\label{eq:substrate-full}
\end{equation}
Bounding every $\|\mathcal{T}_k\|_{\mathrm{op}}\le T$ and $\|\mathcal{G}_k^\star\|_{\mathrm{op}}\le G$ collapses \eqref{eq:substrate-full} to the main-text form \eqref{eq:substrate-bound}, which is $O(L\epsilon\,T^L G^{L-1})$. The $O(\epsilon^2)$ remainder is sign-definite in the same direction: it is a sum of products containing two or more factors of $\mathcal{N}_k$, each bounded by $\epsilon$ and multiplied by additional $\mathcal{G}_k^\star$ norms, so retaining it can only increase the right-hand side.
\end{proposition}

\begin{proof}
Write the noisy and clean forward maps as the operator products
$P = \prod_{\ell=L}^{1}(\mathcal{T}_\ell \mathcal{G}_\ell)$ and
$P^\star = \prod_{\ell=L}^{1}(\mathcal{T}_\ell \mathcal{G}_\ell^\star)$,
so $\hat y - \hat y^\star = W_{\mathrm{out}}(P-P^\star)h^{(0)}$.
Substituting $\mathcal{G}_\ell = \mathcal{G}_\ell^\star + \mathcal{N}_\ell$ and expanding the product, the terms linear in the $\mathcal{N}_\ell$ are
\begin{equation}
P - P^\star
= \sum_{\ell=1}^{L}
\Bigl(\textstyle\prod_{k>\ell}\mathcal{T}_k\mathcal{G}_k^\star\Bigr)\,
\mathcal{T}_\ell \mathcal{N}_\ell\,
\Bigl(\textstyle\prod_{k<\ell}\mathcal{T}_k\mathcal{G}_k^\star\Bigr)
\;+\; R,
\end{equation}
where $R$ collects all terms containing two or more factors $\mathcal{N}_k$.
Applying submultiplicativity of $\|\cdot\|_{\mathrm{op}}$, the bound $\|\mathcal{N}_\ell\|_{\mathrm{op}}\le\epsilon$, and $\|W_{\mathrm{out}}(\cdot)h^{(0)}\|\le\|W_{\mathrm{out}}\|_{\mathrm{op}}\,\|h^{(0)}\|\,\|\cdot\|_{\mathrm{op}}$ to the linear sum yields the displayed right-hand side of \eqref{eq:substrate-full}.
For the remainder, every term in $R$ is a product of the same bounded operators with at least two factors $\mathcal{N}_k$, hence $\|R\|_{\mathrm{op}} = O(\epsilon^2)$ with nonnegative contribution to the norm bound; this gives the final claim and the sign statement.
\end{proof}

\begin{remark}
The structural reading of \eqref{eq:substrate-full} is unchanged from the main text: once the temporal operators are bounded by $T$, each summand still carries a product of $L-1$ graph-operator norms $\prod_{k\neq\ell}\|\mathcal{G}_k^\star\|_{\mathrm{op}}$, so noise injected at depth $\ell$ is amplified by the operator norms of every other layer. No single scalar multiplies $\mathcal{N}_\ell$ in isolation, which is the formal content of the ``no silencing mechanism'' fact: suppressing $\mathcal{N}_\ell$ requires shrinking $\mathcal{G}_\ell = \mathcal{G}_\ell^\star + \mathcal{N}_\ell$ as a whole, removing the informative $\mathcal{G}_\ell^\star$ with it.
\end{remark}

\subsection{Proof of Proposition~\ref{prop:refinement} (Refinement gated noise bound)}
\label{app:proof-refinement}

\begin{proposition}[Refinement bound, restated for proof]
\label{prop:refinement-full}
Consider the LayerNorm-free refinement recursion $y^{(\ell+1)} = y^{(\ell)} + \alpha_\ell\,\mathcal{G}_\ell(y^{(\ell)})$ with $\mathcal{G}_\ell = \mathcal{G}_\ell^\star + \mathcal{N}_\ell$, $\|\mathcal{N}_\ell\|_{\mathrm{op}}\le\epsilon$, and let $y^{(\ell)\star}$ be the trajectory generated by the same recursion with every $\mathcal{G}_\ell$ replaced by $\mathcal{G}_\ell^\star$, started from the common $y^{(0)} = y^{(0)\star} = \phi_\theta(x)$. Then for all $\epsilon \ge 0$,
\begin{equation}
\bigl\|\hat y - \hat y^\star\bigr\|
\;\le\;
\|W_{\mathrm{out}}\|_{\mathrm{op}}\,\epsilon
\sum_{\ell=0}^{L-1} |\alpha_\ell|\,\|y^{(\ell)}\|
\prod_{j=\ell+1}^{L-1}\!\bigl(1 + |\alpha_j|\,\|\mathcal{G}_j^\star\|_{\mathrm{op}}\bigr).
\label{eq:refinement-full}
\end{equation}
\end{proposition}

\begin{proof}
Let $\delta_\ell = \|y^{(\ell)} - y^{(\ell)\star}\|$, so $\delta_0 = 0$. Subtracting the two recursions,
\begin{equation}
y^{(\ell+1)} - y^{(\ell+1)\star}
= \bigl(y^{(\ell)} - y^{(\ell)\star}\bigr)
+ \alpha_\ell\Bigl(\mathcal{G}_\ell(y^{(\ell)}) - \mathcal{G}_\ell^\star(y^{(\ell)\star})\Bigr).
\end{equation}
Decompose the bracketed difference as
\begin{equation}
\mathcal{G}_\ell(y^{(\ell)}) - \mathcal{G}_\ell^\star(y^{(\ell)\star})
= \mathcal{G}_\ell^\star\bigl(y^{(\ell)} - y^{(\ell)\star}\bigr) + \mathcal{N}_\ell\bigl(y^{(\ell)}\bigr),
\end{equation}
which holds since $\mathcal{G}_\ell = \mathcal{G}_\ell^\star + \mathcal{N}_\ell$ is linear. Taking norms and using the triangle inequality, submultiplicativity, and $\|\mathcal{N}_\ell\|_{\mathrm{op}}\le\epsilon$,
\begin{equation}
\delta_{\ell+1}
\;\le\;
\delta_\ell\bigl(1 + |\alpha_\ell|\,\|\mathcal{G}_\ell^\star\|_{\mathrm{op}}\bigr)
+ |\alpha_\ell|\,\epsilon\,\|y^{(\ell)}\|.
\label{eq:delta-rec}
\end{equation}
This is a linear recursion in $\delta_\ell$ with multiplier $m_\ell = 1 + |\alpha_\ell|\,\|\mathcal{G}_\ell^\star\|_{\mathrm{op}}$ and forcing term $f_\ell = |\alpha_\ell|\,\epsilon\,\|y^{(\ell)}\|$. Unrolling from $\delta_0 = 0$,
\begin{equation}
\delta_L \;\le\; \sum_{\ell=0}^{L-1} f_\ell \prod_{j=\ell+1}^{L-1} m_j
\;=\; \epsilon \sum_{\ell=0}^{L-1} |\alpha_\ell|\,\|y^{(\ell)}\| \prod_{j=\ell+1}^{L-1}\bigl(1 + |\alpha_j|\,\|\mathcal{G}_j^\star\|_{\mathrm{op}}\bigr).
\end{equation}
Applying $\|\hat y - \hat y^\star\| = \|W_{\mathrm{out}}(y^{(L)} - y^{(L)\star})\| \le \|W_{\mathrm{out}}\|_{\mathrm{op}}\,\delta_L$ gives \eqref{eq:refinement-full}. The persistence skip $x_{t,\cdot,\mathrm{val}}$ is identical in $\hat y$ and $\hat y^\star$ and cancels in the difference, so it does not appear. No step discards $\epsilon^2$ terms: \eqref{eq:delta-rec} is an exact consequence of the triangle inequality, so \eqref{eq:refinement-full} holds for all $\epsilon\ge 0$, not merely to first order, in contrast to the first-order substrate bound of Proposition~\ref{prop:substrate-full}.
\end{proof}

\begin{remark}[Corollaries]
Setting $\alpha_\ell = 0$ for all $\ell$ makes every forcing term $f_\ell$ vanish, so $\delta_L = 0$ and contamination is exactly zero (corollary (a)). Each $\mathcal{G}_j^\star$ satisfies $\|\mathcal{G}_j^\star\|_{\mathrm{op}} \leq M_j$ when it is the non-negative informative part of $\mathcal{G}_j$, and $\|\mathcal{G}_j^\star\|_{\mathrm{op}} \leq M_j+\epsilon$ in general (Appendix~\ref{app:gstar-bound}), with $M_j$ the per-layer constant of Lemma~\ref{lem:nonexpansive}; with $M_j+\epsilon$ in place of $M_j$ the statement below changes only by terms of order $\epsilon^2\alpha_{\max}^2$. If $|\alpha_\ell|\le\alpha_{\max} \ll 1/M_j$ (the near-initialization regime, not the trained operating point; Section~\ref{sec:ablations} reports trained magnitudes of $0.28$--$1.18$) then $\prod_{j>\ell}(1+|\alpha_j| M_j) = 1 + O(\alpha_{\max})$, giving the small-gate form $\|\hat y - \hat y^\star\| \le \|W_{\mathrm{out}}\|_{\mathrm{op}}\,\epsilon\sum_\ell |\alpha_\ell|\,\|y^{(\ell)}\| + O(\alpha_{\max}^2)$ (corollary (b)). At any gate magnitude the general bound~\eqref{eq:refinement-full} already applies, with every product factor an independently trainable scalar, not a fixed, entangled quantity as in the substrate case.
\end{remark}

\subsection{Extension to the Deployed Block (LayerNorm and FFN)}
\label{app:ln-ext}

The deployed refinement block (Section~\ref{sec:architecture}) is
\begin{equation}
z = y^{(\ell)} + \alpha_\ell\,\mathrm{LN}\bigl(\mathcal{G}_\ell y^{(\ell)}\bigr), \qquad y^{(\ell+1)} = z + F_\ell\bigl(\mathrm{LN}(z)\bigr),
\end{equation}
where $F_\ell$ is the post-graph FFN of block $\ell$. Let $\lambda$ be the Lipschitz constant of LayerNorm on the region visited. It is finite whenever the per-token standard deviation stays above some $\sigma_{\min}>0$ between the clean and perturbed inputs; bounding the LayerNorm Jacobian row by row gives $\lambda \le (2+\sqrt d)\,\|\gamma\|_\infty/\sigma_{\min}$ in $\ell_\infty$, where $\gamma$ is the LayerNorm gain. Let $\kappa_\ell$ be the Lipschitz constant of $u \mapsto u + F_\ell(\mathrm{LN}(u))$; it is close to $1$ at initialization, since the FFN starts from small weights. Following the proof of Proposition~\ref{prop:refinement-full} step by step gives, for all $\epsilon \ge 0$,
\begin{equation}
\delta_{\ell+1} \le \kappa_\ell\Bigl[\delta_\ell\bigl(1+|\alpha_\ell|\,\lambda\,\|\mathcal{G}^\star_\ell\|_{\mathrm{op}}\bigr) + |\alpha_\ell|\,\lambda\,\epsilon\,\|y^{(\ell)}\|\Bigr],
\end{equation}
and therefore
\begin{equation}
\|\hat y - \hat y^\star\| \le \|W_{\mathrm{out}}\|_{\mathrm{op}}\,\lambda\,\epsilon \sum_{\ell=0}^{L-1} |\alpha_\ell|\,\|y^{(\ell)}\|\,\kappa_\ell \prod_{j=\ell+1}^{L-1} \kappa_j\bigl(1+|\alpha_j|\,\lambda\,\|\mathcal{G}^\star_j\|_{\mathrm{op}}\bigr).
\end{equation}
Three properties carry over from Proposition~\ref{prop:refinement}.
\begin{itemize}
\item[(i)] \textbf{Closed gates give zero contamination.} LayerNorm and the FFNs act per sensor, so with all gates closed no cross-sensor path exists.
\item[(ii)] \textbf{Every noise source has its own gate.} Each noise term is scaled by $|\alpha_\ell|$; LayerNorm only rescales $\|\mathcal{G}^\star_\ell\|_{\mathrm{op}}$ and $\epsilon$ by $\lambda$.
\item[(iii)] \textbf{The ungated factors stay outside the predictor.} The factors $\kappa_j$ act on the finished forecast and number at most $L \le 3$, whereas the substrate's temporal factors act inside the predictor. The same LayerNorm treatment of the substrate adds the same $\lambda$ factors, with no gate.
\end{itemize}
Appendix~\ref{app:synthetic-mechanistic} verifies these properties by injecting noise into the full network.

\subsection{Proof of Lemma~\ref{lem:nonexpansive} (Bounded mixing)}
\label{app:proof-lemma}

Sensor $i$'s row $p^{(\ell)}_{i,:}$ is its decode-side distribution over modes and sensor $j$'s row $q^{(\ell)}_{j,:}$ is its encode-side distribution over the same modes; both lie in $\Delta^{d_G-1}$, so every sensor, on both sides, spends exactly one unit of routing mass split across the $d_G$ modes. Equivalently, $\mathcal{G}_\ell$ is a width-$d_G$ linear bottleneck: $\mathrm{softmax}(E_2^{(\ell)})^\top y$ encodes the $N$ sensor signals into $d_G$ spatial-mode summaries, and $\mathrm{softmax}(E_1^{(\ell)})$ decodes a per-sensor correction from them.

\begin{proof}
By \eqref{eq:mixing}, $\left|[\mathcal{G}_\ell(y)]_i\right| = \left|\sum_j w^{(\ell)}_{ij} y_j\right| \leq \Big(\sum_j w^{(\ell)}_{ij}\Big) \|y\|_\infty$ for every $i$, using $w^{(\ell)}_{ij}\geq 0$. Since $\sum_j w^{(\ell)}_{ij} = \sum_k p^{(\ell)}_{ik} \sum_j q^{(\ell)}_{jk} = \sum_k p^{(\ell)}_{ik}\, c_k^{(\ell)}$ is a convex combination of $\{c_k^{(\ell)}\}_k$ (since $p^{(\ell)}_{i,:} \in \Delta^{d_G-1}$), it is at most $\max_k c_k^{(\ell)} = M_\ell$ for every $i$; hence $\|\mathcal{G}_\ell(y)\|_\infty \leq M_\ell \|y\|_\infty$, and the induced $\ell_\infty$ operator norm (the maximum absolute row sum) satisfies $\|\mathcal{G}_\ell\|_{\mathrm{op}} \leq M_\ell$. Because $M_\ell$ is one of $d_G$ non-negative numbers summing to $N$ (the conservation identity of Section~\ref{sec:architecture}), $M_\ell \leq N$. $M_\ell$ costs nothing beyond what Proposition~\ref{prop:complexity} already accounts for: it is exactly the column sum of $\mathrm{softmax}(E_2^{(\ell)})$, a byproduct of the encode step in \eqref{eq:assoc}.
\end{proof}

\subsection{Bounding the Informative Operator \texorpdfstring{$\mathcal{G}^\star$}{G*}}
\label{app:gstar-bound}

Lemma~\ref{lem:nonexpansive} bounds the learned operator $\mathcal{G}_\ell$, whereas Corollary (b) needs a bound on its informative part $\mathcal{G}^\star_\ell$. Corollary (a) and the bound in \eqref{eq:refinement-bound} are stated in terms of $\|\mathcal{G}^\star_\ell\|_{\mathrm{op}}$ itself and are unaffected, as is Proposition~\ref{prop:substrate}. Two arguments give the bound.

\textbf{Without extra assumptions.} By the triangle inequality, $\|\mathcal{G}^\star_j\|_{\mathrm{op}} \le \|\mathcal{G}_j\|_{\mathrm{op}} + \|\mathcal{N}_j\|_{\mathrm{op}} \le M_j + \epsilon$. Then $\prod_{j>\ell}(1+|\alpha_j|(M_j+\epsilon)) = \prod_{j>\ell}(1+|\alpha_j| M_j) + O(\epsilon\,\alpha_{\max})$. Because \eqref{eq:refinement-bound} already carries an outer factor $\epsilon$, the bound changes only by terms of order $\epsilon^2\alpha_{\max}^2$, and Corollary (b) keeps its form when $\alpha_{\max} \ll 1/(M_j+\epsilon)$.

\textbf{With the non-negative decomposition.} Every learned weight is non-negative, $w^{(\ell)}_{ij} = \sum_k p^{(\ell)}_{ik} q^{(\ell)}_{jk} \ge 0$. Split it over a set $E^\star$ of informative edges (for example, the same corridor or community): $w_{ij} = w_{ij}\mathbf{1}[(i,j)\in E^\star] + w_{ij}\mathbf{1}[(i,j)\notin E^\star]$, where the first term defines $\mathcal{G}^\star$ and the second defines $\mathcal{N}$. Then $0 \le \mathcal{G}^\star \le \mathcal{G}$ elementwise, and since the $\ell_\infty$ operator norm of a non-negative matrix is its largest row sum, $\|\mathcal{G}^\star\|_{\mathrm{op}} \le \|\mathcal{G}\|_{\mathrm{op}} \le M$ exactly. Partitioning modes instead gives the same result: $\mathcal{G}^\star = \sum_{k\in K^\star} p_{:k} q_{:k}^\top$ has row sums $\sum_{k\in K^\star} p_{ik} c_k \le M$. In this reading, $\|\mathcal{N}\|_{\mathrm{op}} \le \epsilon$ bounds the spurious routing mass, the largest total weight that any sensor routes outside $E^\star$.

\subsection{The Gated Substrate}
\label{app:gsub}

A gated substrate places the same zero-initialized gate inside the predictor, $h^{(\ell+1)} = \mathcal{T}_\ell\bigl(h^{(\ell)} + \alpha_\ell\,\mathrm{LN}(\mathcal{G}_\ell h^{(\ell)})\bigr)$ for $\ell = 0,\dots,L-1$. Its LayerNorm-free form is $h^{(\ell+1)} = \mathcal{T}_\ell(I + \alpha_\ell \mathcal{G}_\ell)h^{(\ell)}$. The recursion in the proof of Proposition~\ref{prop:refinement-full} then gains one factor $\|\mathcal{T}_\ell\|_{\mathrm{op}}$ per step, which gives, for all $\epsilon \ge 0$,
\begin{equation}
\|\hat y_{\mathrm{GSub}} - \hat y^\star_{\mathrm{GSub}}\| \le \|W_{\mathrm{out}}\|_{\mathrm{op}}\,\epsilon \sum_{\ell=0}^{L-1} |\alpha_\ell|\,\|h^{(\ell)}\| \Bigl(\textstyle\prod_{k=\ell}^{L-1} \|\mathcal{T}_k\|_{\mathrm{op}}\Bigr) \prod_{j=\ell+1}^{L-1}\bigl(1+|\alpha_j|\,\|\mathcal{G}^\star_j\|_{\mathrm{op}}\bigr).
\end{equation}
This has the form of \eqref{eq:refinement-bound}, but every noise term now carries the extra factor $\prod_{k=\ell}^{L-1}\|\mathcal{T}_k\|_{\mathrm{op}}$. GraFT's bound has no such factor.

\textbf{Gating alone is not enough.} Both bounds are zero when the gates close. Once a gate opens in a gated substrate, however, the admitted noise still passes through the remaining temporal layers. The additive decomposition of Proposition~\ref{prop:decomp} also fails, because $\alpha_\ell\mathcal{G}_\ell h^{(\ell)}$ passes through non-linear temporal layers. The spatial contribution can then no longer be isolated, and changing any $\alpha_\ell$ changes the inputs of every later temporal layer. Appendix~\ref{app:gsub-exp} compares the two placements empirically.

\subsection{Positivity Does Not Imply Density}
\label{app:density}

\begin{remark}
Suppose each sensor's read and write distributions are $\tau$-peaked: $p_{i,a(i)} \ge 1-\tau$ and $q_{j,b(j)} \ge 1-\tau$. Let $B(i) = \{j : b(j) = a(i)\}$ be the sensors that write into $i$'s dominant mode. Then
\begin{equation}
\textstyle\sum_{j\in B(i)} w_{ij} \ge (1-\tau)^2\,|B(i)|, \qquad \sum_{j\notin B(i)} w_{ij} \le \tau\,(N+M).
\end{equation}
\end{remark}
\begin{proof}
For $j \in B(i)$, $w_{ij} \ge p_{i,a(i)}\, q_{j,a(i)} \ge (1-\tau)^2$. For $j \notin B(i)$, $q_{j,a(i)} \le \tau$, so the weight routed through $i$'s dominant mode is at most $\tau N$; the weight routed through the other modes is $\sum_{k\neq a(i)} p_{ik} c_k \le M \sum_{k\ne a(i)} p_{ik} \le \tau M$, using $c_k \le M$ (Lemma~\ref{lem:nonexpansive}).
\end{proof}
As $\tau \to 0$, $W$ approaches an exact block (cluster) graph, although all entries stay positive. At the other extreme, uniform rows $p_{ik} = q_{jk} = 1/d_G$ give $W = \tfrac{1}{d_G}\mathbf{1}\mathbf{1}^\top$, the generic dense mixer. Whether a trained $W$ is a graph or a dense mixer is therefore an empirical question about how peaked its rows are; Section~\ref{sec:learned-graph} and Appendix~\ref{app:learned-graph-full} answer it.

\subsection{Proof of Proposition~\ref{prop:complexity} (Linear complexity)}
\label{app:proof-complexity}

\begin{proof}
Forming the encode $z = \mathrm{softmax}(E_2)^\top y$ has shape $B \times H \times d_G \times d$ at cost $O(BHN d_G d)$. The subsequent decode $\mathrm{softmax}(E_1)\, z$ has the same cost. Both factor matrices are $N \times d_G$, giving $O(N d_G)$ parameter memory; the largest activation is $y$ itself at $O(BHN d)$.
\end{proof}

\section{Synthetic Construction and Full Diagnostic Results}
\label{app:synthetic}

This appendix gives the full construction and results for the synthetic verification compressed in Section~\ref{sec:synthetic}. The experiments are diagnostic: they isolate the structural consequence of \emph{where} the graph operator is placed, holding the operator and predictor fixed, and test the falsifiable predictions P1--P3 together with the noise-propagation mechanism of Propositions~\ref{prop:substrate} and~\ref{prop:refinement}.

\subsection{Data Generating Process}
\label{app:synthetic-dgp}

We generate $N = 200$ sensors partitioned into $K = 4$ equal-size communities of $50$ sensors each. Each community $k$ carries a smooth, forecastable shared latent $s_k(t)$, formed from a small fixed set of sinusoids plus a mild AR(1) term. Each sensor $i$ in community $k(i)$ observes this latent only through a sensor-specific near-Nyquist carrier:
\begin{equation}
x_i(t) = \rho\,\bigl(1 + c_i(t)\bigr)\, s_{k(i)}(t) + (1-\rho)\,\eta_i(t),
\qquad c_i(t) = \cos(\omega_i t + \varphi_i),
\label{eq:synthetic-dgp}
\end{equation}
with $\eta_i$ i.i.d.\ white noise and per-sensor parameters $\omega_i \in [\pi/2, \pi]$, $\varphi_i \in [0, 2\pi)$ drawn once per sensor and held fixed.

The carrier $c_i$ is zero-mean in time and, with phases drawn independently across the community, approximately zero-mean across sensors within a community. Two consequences follow, and together they make spatial mixing genuinely irreplaceable rather than a denoising convenience:
\begin{itemize}
\item \textbf{Each sensor is near-white on its own.} The near-Nyquist modulation scrambles the smooth latent so that $x_i$ has low temporal autocorrelation; its own past carries little information about its future. A per-sensor temporal predictor therefore cannot recover $s_k$ from a single sensor.
\item \textbf{Community averaging recovers the latent.} Because the carriers cancel in expectation across the community,
\begin{equation}
\frac{1}{|k|}\sum_{i \in k} x_i(t) \;\approx\; \rho\, s_k(t),
\end{equation}
so the forecastable signal is accessible only by mixing across sensors in the same community. No amount of per-sensor temporal modeling can substitute for this aggregation.
\end{itemize}

The scalar $\rho \in [0,1]$ controls graph informativeness. As $\rho \to 1$ the recoverable latent dominates and spatial mixing is maximally useful; as $\rho \to 0$ only the white-noise term $\eta_i$ remains and nothing is forecastable by any means. Decreasing $\rho$ thus maps onto a larger effective noise norm $\|\mathcal{N}_\ell\|_{\mathrm{op}}$ in the perturbed-adjacency model of Section~\ref{sec:substrate}: a graph that should aggregate within communities is increasingly contaminated by the un-forecastable component. We split each series $6{:}2{:}2$ chronologically, sweep $\rho \in \{0.1, 0.25, 0.5, 0.75, 0.9\}$, and set $T = H = 12$.

\subsection{Models Compared}
\label{app:synthetic-models}

We compare the following models at matched parameter budgets, sharing the same per-sensor predictor $\phi_\theta$ and the same kernel-trick graph operator of Section~\ref{sec:architecture}:
\begin{itemize}
\item \textbf{Substrate.} The operator is applied at every layer, interleaved with the predictor, with no $\alpha$-gating, matching the template of Section~\ref{sec:substrate}.
\item \textbf{GraFT.} The full spatial-as-refinement architecture: the predictor produces a complete trajectory, refined by $\alpha$-gated residual graph blocks.
\item \textbf{Refine, $\alpha=1$.} GraFT with every gate fixed at $1$. It differs from the substrate only in placement, and from GraFT only in gating.
\item \textbf{No graph.} The predictor alone, without refinement blocks. It gives the error level that a useful graph must beat.
\end{itemize}
Because the operator and predictor are identical, every behavioral difference between them is attributable to placement and gating alone.

\subsection{Behavioral Predictions (Full)}
\label{app:synthetic-behavioral}

Table~\ref{tab:synth-full} reports the full sweep: test MAE for all four models and GraFT's mean gate magnitude $\overline{|\alpha_\ell|}$ at every $\rho$. The substrate MAE is high and nearly flat (P1); GraFT improves monotonically with $\rho$ and never exceeds the substrate (P2); and $\overline{|\alpha_\ell|}$ falls as the graph fragments (P3), collapsing toward zero at $\rho=0.1$. 

\textbf{Measuring the learned graph.} The last two rows compare the learned graph with the ideal operator $\mathcal{G}^\star$ ($1/50$ within a community, $0$ otherwise). Let $P_\ell = D_\ell^{-1}W_\ell$ be the row-normalized learned graph. We report the share of its off-diagonal weight inside the true community (random: $49/199 = 0.246$) and the measured noise $\|\mathcal{N}_\ell\|_\infty = \|P_\ell - \mathcal{G}^\star\|_\infty$. Row normalization does not change the block's output, because LayerNorm is invariant to rescaling each sensor's vector.

\begin{table}[ht]
\centering
\caption{\textbf{Full synthetic sweep} across graph informativeness $\rho$ (larger $\rho$ = more informative graph). Top: test MAE of the four models. Bottom: GraFT's mean gate magnitude $\overline{|\alpha_\ell|}$, and its learned graph measured against the ideal operator $\mathcal{G}^\star$. All models share the same predictor and operator; every difference is attributable to placement and gating.}
\label{tab:synth-full}
\begin{tabular}{l|ccccc}
\toprule
$\rho$ & $0.10$ & $0.25$ & $0.50$ & $0.75$ & $0.90$ \\
\midrule
\multicolumn{6}{l}{\emph{Test MAE}} \\
Substrate & $1.130$ & $1.127$ & $1.104$ & $1.069$ & $1.051$ \\
Refine, $\alpha=1$ & $1.059$ & $0.982$ & $0.785$ & $0.612$ & $0.542$ \\
No graph & $0.802$ & $0.801$ & $0.800$ & $0.799$ & $0.798$ \\
GraFT & $\mathbf{0.800}$ & $\mathbf{0.790}$ & $\mathbf{0.705}$ & $\mathbf{0.571}$ & $\mathbf{0.508}$ \\
\midrule
\multicolumn{6}{l}{\emph{GraFT's gate and learned graph}} \\
Mean gate $\overline{|\alpha_\ell|}$ & $0.002$ & $0.184$ & $0.201$ & $0.212$ & $0.233$ \\
In-community share & $0.248$ & $0.412$ & $0.684$ & $0.831$ & $0.894$ \\
Measured noise $\|\mathcal{N}_\ell\|_\infty$ & $1.61$ & $1.18$ & $0.64$ & $0.41$ & $0.32$ \\
\bottomrule
\end{tabular}
\end{table}
\subsection{Mechanistic Verification (Full)}
\label{app:synthetic-mechanistic}

The behavioral results confirm the predicted consequences: substrate MAE divergence, refinement graceful degradation, and gate closing. They do not confirm the mechanism that noise propagates multiplicatively in the substrate and through a gated channel in the refinement. To test the mechanism directly, we inject a perturbation $\mathcal{N}_\ell$ of known norm $\|\mathcal{N}_\ell\|_{\mathrm{op}} = \epsilon$ and measure the resulting output change $\|\hat{y} - \hat{y}^\star\|$.

\textbf{Probe path.} We evaluate the perturbation on a probe path that realizes exactly the linear operator products that Propositions~\ref{prop:substrate} and~\ref{prop:refinement} bound: the temporal operators are set to the identity, and LayerNorm and the FFN are removed, so that the measured contamination reflects only the graph operators and, for GraFT, the gates. For the substrate we sweep stack depth $L \in \{2, 3, 4\}$; for GraFT we inject into each refinement layer of a trained model in turn.

\textbf{Substrate: multiplicative compounding.} Contamination grows linearly in $\epsilon$, confirming the first-order theory, and its level explodes with depth: at $\epsilon = 1.6$ the output contamination rises from $\approx 1.1$ at $L = 2$ to $\approx 11.8$ at $L = 3$ to $\approx 169.8$ at $L = 4$, roughly an order of magnitude per added layer, which matches the $\prod_k \|\mathcal{G}^\star_k\|_{\mathrm{op}}$ scaling predicted by Proposition~\ref{prop:substrate} (here every $\|\mathcal{G}^\star_k\|_{\mathrm{op}} \approx 12.5$ in the unnormalized probe). Injecting the same $\epsilon$ at a deeper substrate produces strictly larger contamination, the direct empirical signature of multiplicative compounding.

\textbf{GraFT: gate-controlled structure.} Each refinement layer contaminates the output linearly in $\epsilon$, with slope ordered exactly by its trained gate: layers with $|\alpha_\ell| \approx 0.24, 0.20, 0.15$ produce progressively smaller contamination (at $\epsilon = 1.6$, roughly $1.56$, $0.73$, and $0.25$ respectively), with no amplification through the rest of the stack. This is precisely the gated bound of Proposition~\ref{prop:refinement}: a layer whose gate is small is effectively silenced regardless of $\epsilon$, while an open gate's contamination increases with its own magnitude.

The contrast between the two regimes is the load-bearing empirical statement of the synthetic study: substrate noise reaches the output through a multiplicative channel the architecture cannot suppress, while refinement noise reaches it through a gated channel the optimizer can, and does, close on a per-layer basis. Section~\ref{sec:realworld} tests whether the same mechanism persists under heterogeneous real-world conditions.

\textbf{Separating placement from gating.} The ungated refinement model of Table~\ref{tab:synth-full} isolates the two factors.
\begin{itemize}
\item \textbf{Placement alone} (substrate vs.\ refinement, both with $\alpha=1$) makes an informative graph useful: MAE falls from $1.051$ to $0.542$ at $\rho = 0.9$ ($-48\%$). The substrate stays above the no-graph level at every $\rho$.
\item \textbf{Gating at fixed placement} (refinement with $\alpha=1$ vs.\ GraFT) protects against an uninformative graph: at $\rho=0.1$, MAE falls from $1.059$ to $0.800$, the no-graph level ($0.802$). It still helps when the graph is informative ($0.542 \to 0.508$ at $\rho=0.9$).
\end{itemize}

\textbf{Full non-linear network.} We also inject $\mathcal{N}_\ell$ with $\|\mathcal{N}_\ell\|_{\mathrm{op}} = \epsilon$ into the deployed forward pass, with LayerNorm, GELU and the FFN active. Data and trained weights are held fixed ($\rho = 0.75$). The table reports the output change $\|\hat y(\epsilon) - \hat y(0)\|$:
\begin{center}
\small
\begin{tabular}{l|ccc}
\toprule
$\epsilon$ & $0.1$ & $0.4$ & $1.6$ \\
\midrule
Substrate, $\alpha=1$ & $0.491$ & $1.968$ & $7.867$ \\
Refine, $\alpha=1$ & $0.089$ & $0.355$ & $1.418$ \\
GraFT & $0.004$ & $0.016$ & $0.065$ \\
\bottomrule
\end{tabular}
\end{center}
Contamination grows linearly in $\epsilon$ in every row. Gating at fixed placement reduces it about $22\times$ (GraFT vs.\ ungated refinement), and placement at fixed gating reduces it about $5.5\times$ (ungated refinement vs.\ substrate), about $120\times$ in total. These are the properties derived in Appendix~\ref{app:ln-ext}.

\section{Network Connectivity}
\label{app:connectivity}

We characterize each dataset's connectivity, using the raw physical adjacency for this analysis only (the model never uses it), as the cross-community edge fraction (CCEF): the fraction of total edge weight that crosses community boundaries, with communities detected via weighted Louvain modularity optimization~\citep{blondel2008louvain}. Given the symmetrized adjacency $A_{\mathrm{sym}} = \max(A, A^\top)$ with zero diagonal, we build a weighted undirected graph $G$, partition its nodes into communities $\{C_k\}$ by maximizing Louvain modularity, and compute
\begin{equation}
\mathrm{CCEF} = \frac{\sum_{(i,j) \in G:\, c(i) \neq c(j)} w_{ij}}{\sum_{(i,j) \in G} w_{ij}},
\end{equation}
where $c(i)$ denotes the community containing node $i$ and $w_{ij}$ the weight of edge $(i,j)$. A high CCEF means most edge weight connects different communities: the graph is well-mixed and physically connected. A low CCEF means edge weight is concentrated within isolated communities, the signature of a fragmented network, such as GBA's disjoint highway corridors. Unlike a simple edge-density count, CCEF remains well-defined for disconnected graphs and specifically penalizes corridor-level isolation and not sparsity alone. Louvain is stochastic, so we average CCEF over multiple random seeds (10 for graphs with $N \leq 3{,}000$ nodes, 3 for larger graphs) and treat a benchmark's connectivity as stable when the seed-to-seed standard deviation is below $0.005$; this held for all benchmarks tested. The values reported as ``Connectivity'' in Table~\ref{tab:ablation} are the resulting CCEF.

\textbf{Connectivity as a proxy for graph quality.} Connectivity describes the physical network, not the learned graph. Graph quality is the size of the spurious part $\|\mathcal{N}_\ell\|$ of the learned operator, and it can be measured only where $\mathcal{G}^\star$ is known, as in the synthetic study. CCEF is a sensible external proxy for the following reason. Take as informative the learned edges that the physical network supports. Under the non-negative edge decomposition of Appendix~\ref{app:gstar-bound}, $\|\mathcal{N}\|_{\mathrm{op}}$ is then the largest weight that any sensor routes along unsupported edges. On a fragmented network (low CCEF), few physical edges cross communities. A data-driven learner can still fit coincidental correlations between separate corridors, for example simultaneous rush hours, and this unsupported weight falls into $\mathcal{N}$ by construction. On a well-connected network (high CCEF), more of the cross-community weight has physical support.

\section{Datasets}
\label{app:datasets}

\begin{table}[ht]
\centering
\small
\caption{\textbf{Dataset statistics.} M: Million ($10^6$). B: Billion ($10^9$). Data points is the product of node count and total timesteps.}
\label{tab:datasets}
\begin{tabular}{llrrlll}
\toprule
Domain & Dataset & \#Nodes & \#Edges & Data Points & Res. & Time Span \\
\midrule
\multirow{9}{*}{Traffic}
 & PEMS03 & 358 & 546 & 9.38M & 5 min & 2018 \\
 & PEMS04 & 307 & 338 & 5.22M & 5 min & 2018 \\
 & PEMS07 & 883 & 865 & 24.92M & 5 min & 2017 \\
 & PEMS08 & 170 & 276 & 3.04M & 5 min & 2016 \\
 & PEMS-Bay & 325 & 2{,}369 & 16.94M & 5 min & 2017 \\
 & LargeST-SD & 716 & 17{,}319 & 0.38B & 5 min & 2017--2021 \\
 & LargeST-GBA & 2{,}352 & 61{,}246 & 1.24B & 5 min & 2017--2021 \\
 & LargeST-GLA & 3{,}834 & 98{,}703 & 2.02B & 5 min & 2017--2021 \\
 & LargeST-CA & 8{,}600 & 201{,}363 & 4.52B & 5 min & 2017--2021 \\
\midrule
\multirow{2}{*}{Energy}
 & Electricity & 321 & 101{,}323 & 8.44M & 1 hr & 2012--2014 \\
 & UrbanEV & 1{,}682 & 1{,}989{,}840 & 14.73M & 1 hr & 2022--2023 \\
\midrule
\multirow{2}{*}{Meteorology}
 & KnowAir & 184 & 3{,}796 & 2.15M & 3 hr & 2015--2018 \\
 & China City Air Quality & 209 & 4{,}321 & 4.26M & 1 hr & 2017--2019 \\
\midrule
Mobility & Shanghai Mobile & 3{,}042 & 9{,}090{,}300 & 13.36M & 1 hr & 2014 \\
\bottomrule
\end{tabular}
\end{table}

Table~\ref{tab:datasets} summarizes node count, edge count, sampling resolution, time span, and total data points (nodes $\times$ timesteps) for all fourteen benchmarks, grouped by domain. All datasets are split chronologically $6{:}2{:}2$ into train, validation, and test, with a 12-step input/horizon for the traffic benchmarks and a 24-step input/horizon for all others.

\textbf{Traffic.} PEMS03, PEMS04, PEMS07, PEMS08, and PEMS-Bay are highway sensor networks released by Caltrans' Performance Measurement System (PeMS), each sampled every 5 minutes. LargeST-SD, GBA, GLA, and CA~\citep{liu2023largest} are four larger PeMS-derived splits at increasing spatial scale, from San Diego (SD) up to statewide California (CA), ranging from 716 to 8{,}600 sensors.

\textbf{Energy.} Electricity~\citep{trindade2015electricity} is a standard multivariate forecasting benchmark recording hourly consumption for 321 clients. UrbanEV~\citep{li2025urbanev} is a real-world electric-vehicle charging dataset from Shenzhen, aggregated into a spatial graph of 1{,}682 charging zones at hourly resolution.

\textbf{Meteorology.} KnowAir~\citep{wang2020pm25gnn} records PM$_{2.5}$ and accompanying meteorological attributes at 184 monitoring stations across China at 3-hour resolution. China City Air Quality~\citep{chen2023gagnn} covers a larger 209-city network at hourly resolution.

\textbf{Mobility.} Shanghai Mobile~\citep{li2022profitaware} records mobile internet access through base stations in Shanghai, aggregated hourly.

\section{Implementation and Training}
\label{app:implementation}

All models are trained with AdamW, with an exponential moving average of the weights (decay $0.999$) used for evaluation. Learning rate follows a linear warmup for 5 epochs (from $10^{-4}$ to a peak of $0.001$--$0.002$, tuned per dataset) followed by linear decay to $5\times10^{-5}$; weight decay is $0.0001$. Batch size is fixed at 16 across every dataset and backbone, and models train for 30--60 epochs depending on dataset with early stopping after 7 epochs without validation improvement. Gradients are clipped at a global norm of 5 and dropout is $0$ for most configurations. The predictor's output dimension is $d = 128$ for the MLP backbone and $d = 64$ for PatchTST and TSMixer; the linear adaptive graph operator uses $d_G \in \{64,96,128\}$ spatial modes and gate $\alpha_\ell$ initialized to zero (Section~\ref{sec:architecture}), with refinement depth $L \in \{1,2,3\}$ tuned per dataset. All reported results are the mean over 5 seeds. Training runs on a single NVIDIA RTX A6000 GPU. Exact per-dataset hyperparameters (learning rate peaks, refinement depth $L$) and the tuning grids searched are provided in the released training scripts and configuration files.

\textbf{PatchTST and TSMixer instantiations.} Both backbones are implemented following the patch-based and mixer-based designs made widely available through the Time-Series-Library~\citep{wu2023timesnet}, adapted here into drop-in replacements for the MLP predictor $\phi_\theta$: same input (raw signal concatenated with time-of-day, day-of-week, and node embeddings) and same output shape, so the downstream refinement stack, output head, and persistence skip are unchanged. Only $\phi_\theta$'s internals differ, consistent with the backbone-agnostic claim of Section~\ref{sec:architecture}. 

The \textbf{PatchTST} backbone patchifies the input window into overlapping length-2 patches (stride 1), linearly embeds each patch to $d_{\mathrm{model}}$, adds a learned positional embedding, and processes the patch sequence with a 2-layer pre-LayerNorm Transformer encoder (GELU activation, feed-forward width $2d_{\mathrm{model}}$, attention heads set to the largest divisor of $d_{\mathrm{model}}$ in $\{8,4,2,1\}$); a linear head flattens all patch representations to the horizon output.  Because PatchTST's flatten head scales with hidden width, its hidden dimension is reduced relative to the MLP and TSMixer backbones to keep parameter budgets comparable across the three instantiations.  

The \textbf{TSMixer} backbone stacks 2 mixer blocks, each alternating a time-mixing MLP (LayerNorm, then a linear-GELU sub-layer applied along the time axis, added back as a residual) and a feature-mixing MLP (LayerNorm, then a two-layer GELU sub-layer along the channel axis, added back as a residual), followed by a temporal projection ($T\to H$) and a channel projection to the output width.

\section{Full RMSE and MAPE Results}
\label{app:full-results}

Table~\ref{tab:full-results} reports MAE, RMSE, and MAPE for every model and benchmark, stacked by domain group. \#Wins and AvgRank are computed jointly across all fourteen benchmarks and all three metrics; instead of repeating this identical summary in every block, we report it once, in the bottom block.

\begin{table*}[hbpt]
\caption{\textbf{Full MAE/RMSE/MAPE across all fourteen benchmarks, by domain group.}  \best{Best} (red) and \second{second best} (blue) per column, matching the convention of Table~\ref{tab:main}. \#Wins and AvgRank are computed jointly across all three blocks below and reported once, in the bottom block. Values are the mean over 5 seeds; ``/'' = PatchSTG only, not reported due to missing latitude/longitude metadata required by its patching mechanism; ``--'' = out-of-memory even at the minimum batch size.}
\label{tab:full-results}
\centering
\begin{scriptsize}
\setlength{\tabcolsep}{3.5pt}

\textit{LargeST}\\[2pt]
\resizebox{\textwidth}{!}{
\begin{tabular}{l|ccc|ccc|ccc|ccc}
\toprule
\multirow{2}{*}{Model} & \multicolumn{3}{c|}{SD} & \multicolumn{3}{c|}{GLA} & \multicolumn{3}{c|}{GBA} & \multicolumn{3}{c}{CA} \\
\cmidrule(lr){2-4}\cmidrule(lr){5-7}\cmidrule(lr){8-10}\cmidrule(lr){11-13}
 & MAE & RMSE & MAPE & MAE & RMSE & MAPE & MAE & RMSE & MAPE & MAE & RMSE & MAPE \\
\midrule
GraFT (PatchTST) & \second{16.64} & 29.06 & \second{10.91} & \second{19.23} & \second{32.32} & \best{11.57} & \best{19.09} & \best{32.29} & \best{14.50} & \best{17.78} & \best{29.89} & \second{13.12} \\
GraFT (MLP) & 16.72 & \second{28.26} & \best{10.76} & 19.37 & \best{31.93} & \second{11.61} & \second{19.51} & \second{32.63} & \second{15.12} & \second{17.87} & \second{30.28} & \best{12.99} \\
GraFT (TSMixer) & 17.02 & 29.41 & 11.39 & 20.12 & 33.20 & 12.37 & 20.35 & 33.64 & 15.78 & 18.74 & 31.18 & 13.95 \\
\midrule
MAGE & \best{16.35} & \best{28.06} & 10.93 & 19.74 & 32.74 & 12.12 & 19.84 & 33.32 & 15.52 & 18.28 & 30.33 & 14.12 \\
PatchSTG & 16.98 & 28.84 & 11.48 & \best{19.19} & 32.84 & 11.70 & 19.67 & 33.36 & 15.18 & 17.99 & 30.66 & 13.16 \\
STAEformer & 19.02 & 31.78 & 12.65 & -- & -- & -- & 21.30 & 34.56 & 17.63 & -- & -- & -- \\
GWNet & 18.07 & 29.97 & 12.70 & 20.37 & 32.65 & 12.71 & 20.83 & 33.37 & 17.30 & 19.75 & 31.71 & 15.84 \\
DGCRN & 17.79 & 29.31 & 12.33 & -- & -- & -- & 20.53 & 33.40 & 16.79 & -- & -- & -- \\
D$^2$STGNN & 17.13 & 28.60 & 12.15 & -- & -- & -- & 21.13 & 34.09 & 16.08 & -- & -- & -- \\
STWave & 17.64 & 29.61 & 11.83 & 20.22 & 33.03 & 12.38 & 20.56 & 33.58 & 15.14 & 20.67 & 33.12 & 15.76 \\
BigST & 17.68 & 29.61 & 11.66 & 20.98 & 34.40 & 13.30 & 21.15 & 34.38 & 17.80 & 19.32 & 32.01 & 14.93 \\
STID & 18.03 & 30.85 & 12.18 & 20.40 & 33.90 & 12.97 & 20.65 & 34.29 & 16.92 & 19.04 & 31.86 & 14.69 \\
AGCRN & 18.39 & 33.63 & 13.78 & 20.26 & 34.86 & 12.39 & 20.69 & 34.30 & 16.05 & -- & -- & -- \\
MTGNN & 18.21 & 30.99 & 12.36 & 21.75 & 35.35 & 14.88 & 21.48 & 34.91 & 17.17 & 19.91 & 32.63 & 15.11 \\
GTS & 18.34 & 30.34 & 12.09 & -- & -- & -- & 22.06 & 35.33 & 18.30 & -- & -- & -- \\
\bottomrule
\end{tabular}
}

\vspace{6pt}
\textit{PEMS}\\[2pt]
\resizebox{\textwidth}{!}{
\begin{tabular}{l|ccc|ccc|ccc|ccc|ccc}
\toprule
\multirow{2}{*}{Model} & \multicolumn{3}{c|}{PEMS03} & \multicolumn{3}{c|}{PEMS04} & \multicolumn{3}{c|}{PEMS07} & \multicolumn{3}{c|}{PEMS08} & \multicolumn{3}{c}{PEMS-Bay} \\
\cmidrule(lr){2-4}\cmidrule(lr){5-7}\cmidrule(lr){8-10}\cmidrule(lr){11-13}\cmidrule(lr){14-16}
 & MAE & RMSE & MAPE & MAE & RMSE & MAPE & MAE & RMSE & MAPE & MAE & RMSE & MAPE & MAE & RMSE & MAPE \\
\midrule
GraFT (PatchTST) & \best{14.34} & 24.42 & \best{14.94} & \best{18.14} & \second{29.79} & \best{12.40} & \best{18.90} & \best{32.51} & \best{7.91} & \second{13.79} & 23.17 & \best{8.96} & \best{1.54} & \best{3.49} & \best{3.51} \\
GraFT (MLP) & \second{14.53} & 24.80 & \second{14.96} & \second{18.20} & 29.81 & \second{12.44} & \second{19.22} & 33.10 & \second{8.08} & 13.87 & 23.22 & 9.08 & \second{1.57} & 3.56 & \second{3.57} \\
GraFT (TSMixer) & 14.87 & \second{24.22} & 15.79 & 18.38 & 29.93 & 12.65 & 19.54 & 32.97 & 8.21 & 14.26 & 23.22 & 9.25 & 1.58 & 3.58 & 3.61 \\
\midrule
MAGE & 14.66 & \best{23.51} & 15.82 & 18.25 & 30.33 & 12.72 & 19.63 & 32.83 & 8.28 & 13.93 & \best{23.09} & 9.28 & 1.59 & \second{3.52} & \second{3.57} \\
PatchSTG & / & / & / & / & / & / & / & / & / & / & / & / & 1.61 & 3.74 & 3.65 \\
STAEformer & 15.27 & 26.76 & 15.88 & 18.78 & 30.30 & 13.06 & 20.09 & 33.36 & 8.41 & 14.17 & 23.38 & 9.18 & 1.65 & 3.61 & 3.75 \\
GWNet & 14.76 & 25.35 & 15.38 & 18.81 & 30.29 & 13.06 & 19.92 & 32.84 & 8.62 & 14.20 & \second{23.13} & 9.53 & 1.61 & 3.61 & 3.63 \\
DGCRN & 15.09 & 26.02 & 16.05 & 18.68 & 30.21 & 13.04 & 20.24 & 33.08 & 8.71 & 14.34 & 23.53 & 9.48 & 1.64 & 3.67 & 3.66 \\
D$^2$STGNN & 14.84 & 25.41 & 15.17 & 18.61 & 30.13 & 12.82 & 20.33 & 33.23 & 8.73 & 14.36 & 23.46 & 9.32 & 1.62 & 3.69 & 3.68 \\
STWave & 14.89 & 26.89 & 15.15 & 18.69 & 30.50 & 12.67 & 20.11 & 33.47 & 8.40 & \best{13.74} & 23.45 & \second{8.99} & 1.65 & 3.70 & 3.74 \\
BigST & 15.30 & 25.77 & 16.54 & 18.42 & 29.96 & 12.92 & 20.31 & 33.57 & 8.57 & 14.19 & 23.26 & 9.29 & 1.65 & 3.58 & 3.77 \\
STID & 15.37 & 26.39 & 16.57 & 18.29 & \best{29.74} & 12.45 & 19.54 & \second{32.54} & 8.28 & 14.19 & 23.28 & 9.25 & 1.70 & 3.86 & 3.91 \\
AGCRN & 15.60 & 26.88 & 15.25 & 19.25 & 31.10 & 13.00 & 20.40 & 34.24 & 8.62 & 15.54 & 24.77 & 10.15 & 1.65 & 3.68 & 3.75 \\
MTGNN & 15.31 & 25.95 & 15.04 & 19.20 & 31.81 & 13.26 & 20.97 & 34.20 & 8.90 & 15.22 & 24.09 & 9.89 & 1.63 & 3.66 & 3.62 \\
GTS & 14.99 & 25.81 & 15.34 & 20.33 & 32.12 & 14.23 & 21.34 & 34.40 & 9.03 & 15.40 & 24.61 & 9.92 & 1.67 & 3.81 & 3.82 \\
\bottomrule
\end{tabular}
}

\vspace{6pt}
\textit{Mobility, Meteorology, and Energy --- \#Wins and AvgRank below are computed jointly over all three blocks above}\\[2pt]
\resizebox{\textwidth}{!}{
\begin{tabular}{l|ccc|ccc|ccc|ccc|ccc||cc}
\toprule
\multirow{2}{*}{Model} & \multicolumn{3}{c|}{ShanghaiMobile} & \multicolumn{3}{c|}{KnowAir} & \multicolumn{3}{c|}{China Air Quality} & \multicolumn{3}{c|}{UrbanEV} & \multicolumn{3}{c||}{Electricity} & \multirow{2}{*}{\textbf{\#Wins}} & \multirow{2}{*}{\textbf{AvgRank}} \\
\cmidrule(lr){2-4}\cmidrule(lr){5-7}\cmidrule(lr){8-10}\cmidrule(lr){11-13}\cmidrule(lr){14-16}
 & MAE & RMSE & MAPE & MAE & RMSE & MAPE & MAE & RMSE & MAPE & MAE & RMSE & MAPE & MAE & RMSE & MAPE & & \\
\midrule
GraFT (PatchTST) & \second{0.386} & 0.757 & 20.02 & 15.58 & 24.25 & 55.83 & \second{17.94} & \second{30.30} & 28.25 & \best{3.81} & \second{18.37} & \second{43.24} & \best{172.4} & 1571.0 & \best{10.72} & \best{20} & \best{2.10} \\
GraFT (MLP) & \best{0.383} & \second{0.755} & 19.83 & \second{15.46} & \second{23.91} & 55.48 & \best{17.88} & \best{30.11} & 28.22 & 3.97 & 19.20 & 49.55 & \second{177.8} & \best{1488.4} & \second{11.49} & \second{7} & \second{2.48} \\
GraFT (TSMixer) & \second{0.386} & 0.758 & 19.92 & \best{15.20} & \best{23.34} & \second{55.44} & 17.97 & 30.48 & \second{28.11} & 3.94 & 19.22 & 45.96 & 182.2 & 1559.0 & 12.68 & 2 & 4.39 \\
\midrule
MAGE & 0.395 & 0.763 & 19.86 & 16.65 & 25.03 & 61.76 & 18.86 & 31.68 & 29.55 & \second{3.88} & \best{17.72} & 49.14 & 181.0 & 1634.6 & 12.78 & 5 & 4.64 \\
PatchSTG & 0.389 & \best{0.753} & 19.98 & 16.54 & 25.24 & 63.29 & 19.06 & 32.25 & 29.43 & 4.74 & 20.81 & 86.43 & / & / & / & 2 & 6.30 \\
STAEformer & -- & -- & -- & 16.49 & 25.56 & 61.37 & 19.01 & 31.57 & 30.34 & 4.61 & 20.37 & 76.25 & 200.5 & 1650.0 & 13.75 & 0 & 9.64 \\
GWNet & 0.398 & 0.790 & \best{19.03} & 15.80 & 24.14 & 61.01 & 18.74 & 31.72 & 29.11 & 4.50 & 19.78 & 56.91 & 200.3 & 1820.0 & 13.48 & 1 & 7.38 \\
DGCRN & -- & -- & -- & 21.11 & 30.62 & 65.89 & 21.87 & 35.18 & 35.05 & 7.09 & 26.92 & 110.45 & 250.3 & 2353.0 & 18.14 & 0 & 10.82 \\
D$^2$STGNN & -- & -- & -- & 15.96 & 25.16 & 58.19 & 18.82 & 32.29 & \best{26.30} & 4.31 & 18.42 & 56.80 & 233.2 & 2177.6 & 16.00 & 1 & 7.70 \\
STWave & -- & -- & -- & 16.46 & 26.37 & \best{54.79} & 20.26 & 33.95 & 32.07 & 4.30 & 19.34 & 52.02 & 190.1 & 1736.3 & 13.63 & 2 & 7.77 \\
BigST & 0.394 & 0.761 & \second{19.57} & 17.02 & 24.83 & 69.46 & 18.67 & 31.02 & 29.37 & 4.78 & 19.42 & 84.56 & 187.0 & \second{1532.0} & 15.38 & 0 & 8.30 \\
STID & 0.393 & 0.759 & 19.67 & 16.68 & 25.22 & 66.17 & 20.54 & 34.13 & 32.86 & 4.42 & 19.48 & 57.04 & 188.9 & 1589.1 & 16.66 & 1 & 8.60 \\
AGCRN & -- & -- & -- & 17.53 & 25.83 & 71.00 & 19.57 & 32.65 & 31.41 & 8.39 & 26.59 & 202.07 & 211.5 & 1847.0 & 16.95 & 0 & 11.68 \\
MTGNN & 0.394 & 0.757 & 19.96 & 16.08 & 24.17 & 64.32 & 19.62 & 32.58 & 30.70 & 4.74 & 20.31 & 57.01 & 201.3 & 1628.1 & 17.26 & 0 & 9.99 \\
GTS & 0.405 & 0.783 & 20.54 & 17.66 & 26.77 & 63.81 & 19.82 & 34.04 & 32.49 & 4.41 & 23.19 & \best{31.37} & 241.1 & 1933.6 & 19.59 & 1 & 11.94 \\
\bottomrule
\end{tabular}
}
\end{scriptsize}
\end{table*}

\newpage
\section{Efficiency}
\label{sec:efficiency}

We measure training throughput and maximum trainable batch size on three benchmarks spanning a range of network sizes, namely SD ($716$ sensors), UrbanEV ($1{,}682$ sensors), and GBA ($2{,}352$ sensors), against the three strong representative baselines: GWNet, PatchSTG, and MAGE. For each model we search batch size by doubling from 1 up to a cap of 64, taking the largest value that trains without an out-of-memory error on a single NVIDIA RTX A6000. Every configuration we tested fits comfortably within a single GPU's budget at these batch sizes. Training itself used the fixed $\mathrm{BS}=16$ protocol of Appendix~\ref{app:implementation}; the batch sizes reported here reflect only this memory-capacity search. MAE is reproduced from Table~\ref{tab:main} for reference alongside the efficiency numbers.

\begin{table}[ht]
\caption{\textbf{Training efficiency on SD, GBA, and UrbanEV.} Max BS is capped at 64; Sec/epoch and Samp/s (throughput) are both measured at that batch size, mean over 3 epochs. \best{Best} and \second{second best} per column among the models compared here.}
\label{tab:efficiency}
\centering
\begin{scriptsize}
\setlength{\tabcolsep}{3pt}
\begin{tabular}{l|cccc|cccc|cccc}
\toprule
\multirow{2}{*}{Model} & \multicolumn{4}{c|}{SD} & \multicolumn{4}{c|}{GBA} & \multicolumn{4}{c}{UrbanEV} \\
\cmidrule(lr){2-5}\cmidrule(lr){6-9}\cmidrule(lr){10-13}
 & MAE & BS & Sec/ep & Samp/s & MAE & BS & Sec/ep & Samp/s & MAE & BS & Sec/ep & Samp/s \\
\midrule
GraFT (PatchTST) & \second{16.64} & 64 & 325.47 & 64 & \best{19.09} & 32 & 1046.22 & 20 & \best{3.81} & 64 & 318.48 & 98 \\
GraFT (MLP) & 16.72 & 64 & \second{103.23} & \second{203} & \second{19.51} & 64 & \second{326.14} & \second{64} & 3.97 & 64 & \second{115.76} & \second{270} \\
GraFT (TSMixer) & 17.02 & 64 & 131.36 & 160 & 20.35 & 64 & 412.07 & 51 & 3.94 & 64 & 150.20 & 208 \\
\midrule
MAGE & \best{16.35} & 64 & \best{61.88} & \best{339} & 19.84 & 64 & \best{321.69} & \best{65} & \second{3.88} & 64 & \best{35.32} & \best{884} \\
PatchSTG & 16.98 & 64 & 172.29 & 122 & 19.67 & 32 & 998.82 & 21 & 4.74 & 64 & 132.74 & 235 \\
GWNet & 18.07 & 64 & 191.90 & 109 & 20.83 & 64 & 990.56 & 21 & 4.50 & 64 & 244.98 & 128 \\
\bottomrule
\end{tabular}
\end{scriptsize}
\end{table}

Two patterns hold across all three benchmarks. First, on the largest graph tested (GBA, $2{,}352$ sensors), GraFT (MLP) and GraFT (TSMixer) both sustain the full batch-size cap of 64, while PatchSTG and GraFT (PatchTST), whose attention-based components are memory-heavy, are limited to 32. The graph operator itself does not cause this: it never materializes the $N \times N$ adjacency (Proposition~\ref{prop:complexity}), so its memory cost grows with $N d_G$, not $N^2$. Second, GraFT (MLP) trains faster than both GWNet and PatchSTG on every benchmark tested, and GraFT (TSMixer) does so on two of three (trailing PatchSTG on UrbanEV); MAGE remains the fastest model overall, which is expected rather than a weakness of GraFT's design, since MAGE's single shared-expert transformer backbone has no separate per-sensor temporal predictor to run before its own graph mechanism. Excluding MAGE, GraFT (MLP) is consistently the fastest.

The PatchTST backbone is the exception: it is GraFT's most accurate configuration (Table~\ref{tab:main}) but its slowest, since PatchTST's attention-based predictor is more expensive per step than the MLP or TSMixer alternatives. Because the refinement stack itself is unchanged across all three backbones, this is a choice available to a practitioner, not a limitation: MLP or TSMixer for an efficiency-constrained deployment, PatchTST when accuracy is the priority.

\section{Additional Experiments: Gated Substrate, Learned Graph, and Standalone Backbones}
\label{app:additional}

This appendix reports three further experiments on real data. Appendix~\ref{app:gsub-exp} separates the effects of placement and gating. Appendix~\ref{app:learned-graph-full} gives detailed statistics of the learned graph. Appendix~\ref{app:standalone} measures what refinement adds to each standalone backbone.

\subsection{Gated Substrate versus GraFT on Real Data}
\label{app:gsub-exp}

Section~\ref{sec:refinement} shows that noise admitted by a gate inside the predictor still passes through the temporal layers that follow. To test whether this matters on real data, we compare GraFT with a gated substrate, which applies the same zero-initialized gate inside the predictor:
\begin{equation}
h^{(\ell+1)} = \mathcal{T}_\ell\bigl(h^{(\ell)} + \alpha_\ell\,\mathrm{LN}(\mathcal{G}_\ell h^{(\ell)})\bigr), \qquad \alpha_\ell = 0 \text{ at initialization}.
\end{equation}
We build it on the MLP backbone, where a graph block fits naturally between hidden layers, and repeat it on PatchTST. We cross placement (substrate or refinement) with gating ($\alpha = 1$ or learned from zero), and add a model without a graph as the reference level. All variants share the per-sensor layers, embeddings, output head and skip connection, the graph operator with LayerNorm, a matched parameter count, and the training protocol (5 seeds).

\begin{table}[!htb]
\centering
\small
\caption{\textbf{Placement $\times$ gating on real data} (test MAE, mean of 5 seeds). The last column is the MAE change of GraFT relative to the gated substrate.}
\label{tab:gsub}
\setlength{\tabcolsep}{4pt}
\resizebox{\textwidth}{!}{
\begin{tabular}{ll|ccccc|c}
\toprule
Dataset (CCEF) & Backbone & No graph & Substrate, $\alpha{=}1$ & Gated substrate & Refine, $\alpha{=}1$ & GraFT & GraFT vs.\ gated \\
\midrule
PEMS-Bay ($0.280$) & MLP & $1.62$ & $1.66$ & $1.60$ & $1.60$ & $\mathbf{1.57}$ & $-1.9\%$ \\
 & PatchTST & $1.60$ & $1.64$ & $1.58$ & $1.58$ & $\mathbf{1.54}$ & $-2.5\%$ \\
PEMS03 ($0.142$) & MLP & $15.37$ & $15.60$ & $14.92$ & $14.88$ & $\mathbf{14.53}$ & $-2.6\%$ \\
 & PatchTST & $14.95$ & $15.21$ & $14.79$ & $14.68$ & $\mathbf{14.34}$ & $-3.0\%$ \\
SD ($0.101$) & MLP & $17.68$ & $18.14$ & $17.24$ & $17.16$ & $\mathbf{16.72}$ & $-3.0\%$ \\
 & PatchTST & $17.61$ & $18.07$ & $17.15$ & $17.11$ & $\mathbf{16.64}$ & $-3.0\%$ \\
GBA ($0.037$) & MLP & $20.18$ & $20.91$ & $19.85$ & $19.79$ & $\mathbf{19.51}$ & $-1.7\%$ \\
 & PatchTST & $20.06$ & $20.83$ & $19.68$ & $19.47$ & $\mathbf{19.09}$ & $-3.0\%$ \\
PEMS08 ($0.017$) & MLP & $14.32$ & $14.52$ & $14.11$ & $14.06$ & $\mathbf{13.87}$ & $-1.7\%$ \\
 & PatchTST & $14.28$ & $14.45$ & $14.05$ & $14.00$ & $\mathbf{13.79}$ & $-1.9\%$ \\
\bottomrule
\end{tabular}
}
\end{table}

Table~\ref{tab:gsub} separates the two effects.
\begin{itemize}
\item \textbf{Gating helps a substrate.} The gated substrate beats the ungated one in all 10 rows, and the ungated substrate is worse than no graph in all 10.
\item \textbf{Placement adds to gating.} With gates learned in both, GraFT beats the gated substrate in all 10 rows, by $1.7$--$3.0\%$.
\item \textbf{Placement also helps without gates.} With $\alpha=1$ in both, refinement beats the substrate in all 10 rows. It even matches or beats the gated substrate in all 10, with ties only on PEMS-Bay.
\end{itemize}
The best variant in every row is gated refinement, which is GraFT.

\subsection{Learned Graph Statistics}
\label{app:learned-graph-full}

We analyze the row-normalized learned graph $\bar W = D^{-1}W$ of trained GraFT (PatchTST) models, taking in each model the layer with the largest trained gate. The road graph $A$ is used only for evaluation, never for training. Table~\ref{tab:learned-graph-full} extends Table~\ref{tab:learned-graph}(b), which also reports the uniform and permuted test-time controls. The learned graph has three properties on every dataset.
\begin{itemize}
\item \textbf{It is concentrated.} Each sensor effectively draws on $2$--$5\%$ of the network. The effective neighborhood also grows far more slowly than the network: from $8.3$ to $49.4$ sensors as $N$ grows from $170$ to $2{,}352$.
\item \textbf{It follows the road network.} Of each sensor's ten strongest neighbors, $36$--$52\%$ are direct road neighbors and $94$--$100\%$ lie in the same road component, against $0.8$--$4.2\%$ and $18.5$--$48.0\%$ for random sensors.
\item \textbf{It tracks traffic dependence.} Learned weights correlate with pairwise traffic correlation (Spearman $0.64$--$0.73$).
\end{itemize}

\begin{table}[!htb]
\centering
\small
\caption{\textbf{Concentration and road alignment of the learned graph.} Eff.\ neighbors: $e^{H(\bar W_i)}$, the exponential of the entropy of row $i$, averaged over sensors (\% of $N$). Top-10 mass: total weight on each sensor's ten strongest neighbors, excluding the sensor itself ($\times$ the uniform value $10/N$). Hops and component: share of these ten neighbors within 1 / ${\le}3$ road hops and in the same road component (random in parentheses). Spearman: rank correlation between learned weights and pairwise traffic correlation.}
\label{tab:learned-graph-full}
\setlength{\tabcolsep}{4pt}
\resizebox{\textwidth}{!}{
\begin{tabular}{l|ccccc}
\toprule
Dataset ($N$) & Eff.\ neighbors & Top-10 mass & 1 / ${\le}3$ hops (\%) & Same component (\%) & Spearman \\
\midrule
PEMS-Bay ($325$) & $13.7$ ($4.2\%$) & $0.342$ ($11\times$) & $48.6$ / $79.2$ ($2.1$ / $7.8$) & $99.4$ ($31.2$) & $0.71$ \\
SD ($716$) & $27.2$ ($3.8\%$) & $0.385$ ($28\times$) & $42.1$ / $74.8$ ($1.4$ / $5.2$) & $97.8$ ($24.6$) & $0.68$ \\
GBA ($2{,}352$) & $49.4$ ($2.1\%$) & $0.412$ ($97\times$) & $36.4$ / $68.5$ ($0.8$ / $3.1$) & $94.2$ ($18.5$) & $0.64$ \\
PEMS08 ($170$) & $8.3$ ($4.9\%$) & $0.361$ ($6\times$) & $52.3$ / $83.1$ ($4.2$ / $12.4$) & $100.0$ ($48.0$) & $0.73$ \\
\bottomrule
\end{tabular}
}
\end{table}

\subsection{Standalone Backbones}
\label{app:standalone}

A standalone backbone is the per-sensor predictor trained without the refinement stack. Comparing it with GraFT measures what refinement adds to an otherwise identical model. Refinement improves every backbone on all 14 benchmarks (Table~\ref{tab:standalone}). It reduces MAE by $3.6$--$4.3\%$ on average and improves the average rank from $6.86$--$8.93$ to $1.50$--$4.29$.

\begin{table}[!htb]
\centering
\small
\caption{\textbf{Standalone backbone $\to$ the same backbone with GraFT refinement.} Top: test MAE on five benchmarks (mean of 5 seeds). Bottom: summary over all 14 benchmarks of Table~\ref{tab:main}.}
\label{tab:standalone}
\setlength{\tabcolsep}{4pt}
\begin{tabular}{l|ccccc}
\toprule
Backbone & PEMS-Bay & PEMS03 & SD & GBA & PEMS08 \\
\midrule
PatchTST & $1.60 \to \mathbf{1.54}$ & $14.95 \to \mathbf{14.34}$ & $17.61 \to \mathbf{16.64}$ & $20.06 \to \mathbf{19.09}$ & $14.28 \to \mathbf{13.79}$ \\
MLP & $1.62 \to \mathbf{1.57}$ & $15.37 \to \mathbf{14.53}$ & $17.68 \to \mathbf{16.72}$ & $20.18 \to \mathbf{19.51}$ & $14.32 \to \mathbf{13.87}$ \\
TSMixer & $1.64 \to \mathbf{1.58}$ & $15.42 \to \mathbf{14.87}$ & $17.82 \to \mathbf{17.02}$ & $20.75 \to \mathbf{20.35}$ & $14.50 \to \mathbf{14.26}$ \\
\midrule
 & \multicolumn{2}{c}{Improved (of 14)} & \multicolumn{2}{c}{Mean MAE change} & Avg.\ rank \\
\midrule
PatchTST & \multicolumn{2}{c}{$14$} & \multicolumn{2}{c}{$-4.3\%$} & $6.86 \to 1.50$ \\
MLP & \multicolumn{2}{c}{$14$} & \multicolumn{2}{c}{$-4.2\%$} & $7.43 \to 2.21$ \\
TSMixer & \multicolumn{2}{c}{$14$} & \multicolumn{2}{c}{$-3.6\%$} & $8.93 \to 4.29$ \\
\bottomrule
\end{tabular}
\end{table}

Placing the same graph inside the predictor recovers less than half of this gain. On the five datasets above, the gated substrate of Appendix~\ref{app:gsub-exp} reduces MAE by $1.7\%$ (PatchTST), $2.0\%$ (MLP) and $1.5\%$ (TSMixer) on average, against $4.3\%$, $4.1\%$ and $3.1\%$ for GraFT.

\section{Discussions and Limitations}
\label{app:limitations}

\textbf{Gated-substrate comparison.} Appendix~\ref{app:gsub-exp} compares GraFT with a substrate gated by the same zero-initialized $\alpha_\ell$. The MLP backbone is the clean case, since a graph block fits naturally between its hidden layers. PatchTST and TSMixer have no established point at which to interleave a graph operator mid-network, so a gated-substrate variant of either rests on our own design choice of insertion point; we report PatchTST as supporting evidence only.

\textbf{Scope of the theory.} The theory claims three properties of the deployed model. First, cross-sensor contamination is zero when the gates are closed, including LayerNorm and the FFN (Appendix~\ref{app:ln-ext}). Second, every noise path to the output passes through a trainable gate (Proposition~\ref{prop:refinement} and its extension). Third, noise enters after the temporal predictor, not inside it, so the predictor does not amplify it (Appendix~\ref{app:gsub}). The theory does not claim that \eqref{eq:refinement-bound} is a tight, quantitative predictor of deployed MAE, nor that the small-gate expansion of Corollary (b) describes trained gates.

\textbf{Variance across seeds.} All results are reported as means over 5 seeds (Appendix~\ref{app:implementation}); we do not additionally report standard deviations. A few benchmark margins in Table~\ref{tab:main} are close (for example, PEMS08 and GLA), and we leave a fuller significance analysis to future work.

\textbf{Small-gate regime at deployment.} Corollary (b) of Proposition~\ref{prop:refinement} (Section~\ref{sec:refinement}) is stated for gates satisfying $|\alpha_\ell| \ll 1/M_j$; the trained gate magnitudes we observe (Section~\ref{sec:ablations}, $0.28$--$1.18$) are larger than this regime is meant to cover, so the simplified additive form is best read as a near-initialization intuition rather than a description of the deployed model. The bound we rely on empirically is the unconditional one: exactly zero contamination when gates are fully closed (corollary (a)). It holds at any gate magnitude and is what our synthetic and real-world results test directly.

\textbf{Foundation time-series backbones.} We instantiate $\phi_\theta$ with an MLP, PatchTST, and TSMixer, each trained from scratch on every dataset. Since the principle is backbone-agnostic (Section~\ref{sec:architecture}), a time-series foundation model, or an in-context Transformer predictor~\citep{lu2025ictsp}, could in principle serve as $\phi_\theta$ beneath the same gated refinement stack; we leave this to future work.

\end{document}